\documentclass[10pt,twocolumn,letterpaper]{article}

\usepackage{cvpr}

\usepackage{microtype}

\renewcommand{\paragraph}[1]{\vspace{.5em}\noindent\textbf{#1}}%

\definecolor{cvprblue}{rgb}{0.21,0.49,0.74}
\usepackage[pagebackref,breaklinks,colorlinks,allcolors=cvprblue]{hyperref}
\usepackage{cuted}
\usepackage{caption}

\def\confName{CVPR}
\def\confYear{2027}

\newif\ifguide

\title{PRED: Proprioception-Aware Event-Stream Decomposition for Independently Moving Objects Segmentation and Forecasting on Humanoids}

\author{Guanxiang Jing$^{1}$ \,\, Zhiling Chen$^{1}$ \,\, Jingzhan Ge$^{1}$ \,\, Ruimin Chen$^{1}$ \,\, Mohsen Imani$^{2}$ \,\, Farhad Imani$^{1}$\\[6pt]
$^{1}$University of Connecticut \qquad $^{2}$University of California, Irvine
}

\begin{document}
\maketitle
\begin{strip}
  \centering
  \includegraphics[width=\textwidth,trim=7bp 341bp 7bp 104bp,clip]{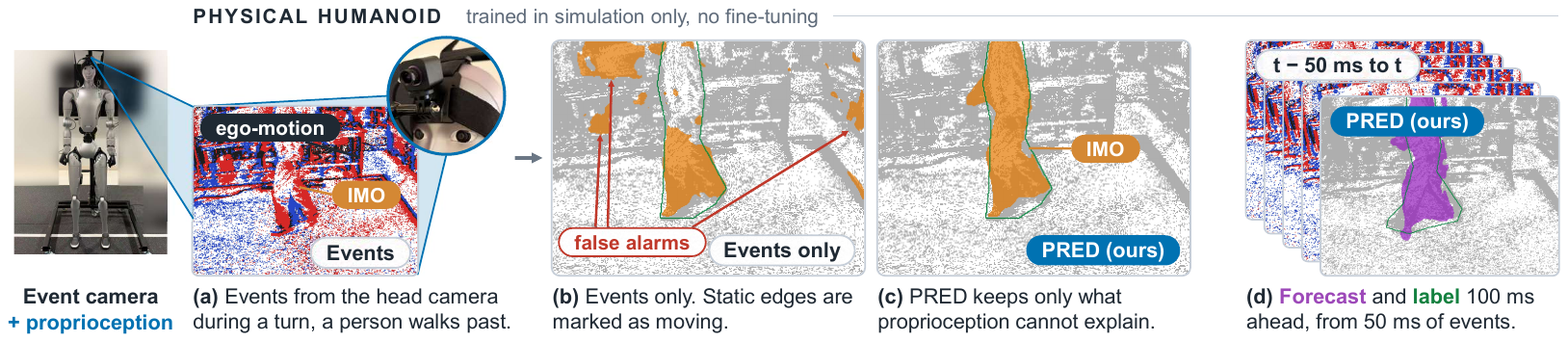}
  \captionsetup{hypcap=false}
  \captionof{figure}{\textbf{Knowing its own motion, a humanoid sees what else moves.} (a) The head-mounted event camera of a physical humanoid that turns in place records a person walking past, while the static scene also sweeps across the image and fires events everywhere. (b) A network that sees only the events also marks static edges as moving. (c) With the robot's proprioception, PRED keeps only the person. (d) PRED forecasts the mask 100\,ms ahead from 50\,ms of events. The window is a selected case, and all models are trained in simulation only.}
  \label{fig:teaser}
\end{strip}

\begin{abstract}
As humanoids begin working among people, they must detect and anticipate whatever moves around them, and event cameras offer the microsecond resolution to do so.
Yet when a humanoid walks, most events come from its own motion.
Event-only methods must infer this motion from the very events they segment and cannot foresee how it will continue.
The robot, however, already measures this motion with joint and inertial sensors and issues the commands that will move it next.
We present Proprioception-Aware Event-Stream Decomposition (PRED), which lets this proprioception explain the events the robot causes and learns only the rest.
From these measurements, PRED renders ego-motion flow, a body mask, and motion-compensated events, then segments background, robot body, and independently moving objects (IMOs).
It forecasts the masks up to 100\,ms ahead by adding a bounded learned residual to the displacement induced by the robot's predicted motion.
On two simulated humanoids, PRED improves object recall by 3.5 to 5.6 points over the same network without proprioception, in both segmentation and 100\,ms forecasts.
On a physical humanoid, without fine-tuning, proprioception cuts false IMO detections during walking sixfold, from 4.2\% to 0.7\% of pixels. Code and benchmark will be released.
\end{abstract}

\section{Introduction}
\label{sec:intro}

Humanoid robots are moving from the lab into human-centered environments~\cite{he2026viral}, where a rolling ball, an opening door, or a passer-by can suddenly enter the robot's path and must be detected and anticipated in time.
Event cameras suit this setting because they report per-pixel brightness changes asynchronously, with microsecond resolution, high dynamic range, and little motion blur~\cite{gallego2022survey}, and already support dynamic obstacle avoidance on quadrotors~\cite{falanga2020dynamic,sanket2020evdodgenet}.
On a humanoid's head, however, an event camera does not see objects; it sees change, and on a walking robot almost everything changes.
Every step jolts the camera, every turn sweeps the static scene across the sensor (Fig.~\ref{fig:teaser}a), and the robot's own arms and hands repeatedly enter the field of view.
In our simulated Unitree H2 benchmark, independently moving objects (IMOs) cause only $14.9\%$ of the events, and most of the rest come from camera ego-motion and the robot's body.

Event-based motion segmentation separates IMOs from camera-induced scene motion~\cite{stoffregen2019motion,mitrokhin2019evimo,zhou2023emsgc}, and recent work also forecasts where IMOs will appear next~\cite{pellerito2026mas}.
Most methods rely on the event stream alone, through contrast maximization~\cite{gallego2018unifying,stoffregen2019motion,yamaki2025iterative} or learned event representations~\cite{mitrokhin2020learning,wang2024unevimo,hua2026border}, so the camera's motion must be inferred from the same events that are being segmented.
On a walking humanoid, abrupt head motion and articulated limbs produce overlapping event patterns that make this inference ambiguous, and static edges are marked as moving objects (Fig.~\ref{fig:teaser}b).
Forecasting is harder still, because the future image location of an object depends on how the camera will move, which past events do not reveal.

Yet a robot is not a passive observer of its own motion.
It measures its joint angles, foot contacts, and inertial motion, and issues the commands that will move it next, so it can estimate its camera motion now and anticipate it a fraction of a second ahead.
The brain solves a related problem with efference copies, copies of its motor commands that predict the sensory consequences of self-motion and separate them from changes in the world~\cite{vonholst1950reafferenz,sperry1950neural,crapse2008corollary}.
Earlier event-based systems compensate ego-motion with inertial or kinematic measurements~\cite{falanga2020dynamic,vasco2017independent}, but they neither segment the robot's visible body nor forecast dense IMO masks.
Instead of asking a network to rediscover the robot's motion from events, we let proprioception explain what it can and ask the network to model only \emph{what proprioception cannot explain} (Fig.~\ref{fig:teaser}c).

\begin{figure*}[t]
  \centering
  \includegraphics[width=\linewidth,trim=91bp 341bp 91bp 99bp,clip]{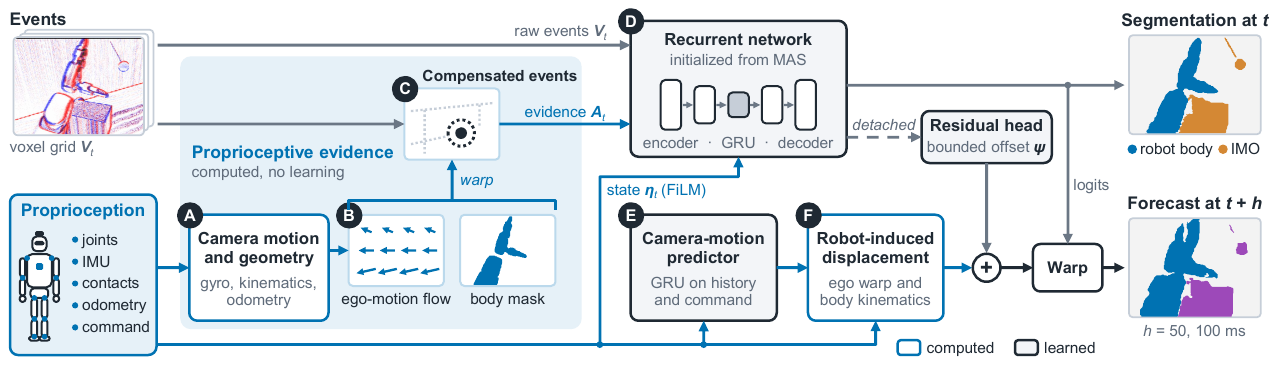}
  \caption{\textbf{Overview of PRED.} Proprioception is converted analytically into an ego-motion flow and a rendered body mask (A, B), which compensate the event stream (C). A recurrent network, modulated by a robot-state vector, segments raw and compensated events into background, robot body, and IMOs (D). A camera-motion predictor forecasts the camera's future motion from proprioception and commands (E), and the forecaster adds a bounded learned residual to the resulting robot-induced displacement (F) to predict the masks at $+50$ and $+100$\,ms. Without proprioception, A, B, and E are bypassed and C is the identity.}
  \label{fig:overview}
\end{figure*}

We present Proprioception-Aware Event-Stream Decomposition (PRED), shown in Fig.~\ref{fig:overview}.
PRED converts inertial measurements, forward kinematics, and base odometry into image-aligned evidence, namely an ego-motion flow, a rendered body mask with its motion, and motion-compensated events.
A recurrent network initialized from Motion-aware Event Suppression (MAS)~\cite{pellerito2026mas} fuses this evidence with the raw events to segment background, robot body, and IMOs.
To forecast, PRED splits the future image displacement into a robot-induced part, computed from predicted camera motion and forward kinematics, and a bounded learned residual, and it warps the current segmentation with their sum up to $100$\,ms ahead (Fig.~\ref{fig:teaser}d).
A robot-free variant, PRED-R, applies the forecasting step to a frozen segmenter, which lets us test it on real handheld recordings. 

In summary, we make three contributions.

\begin{itemize}[leftmargin=*,itemsep=1pt,topsep=2pt]
\item We present a proprioception-aware segmentation method that fuses robot-motion evidence with raw events to separate background, robot body, and IMOs. 
On two simulated humanoids, Unitree H2 and G1, it improves object recall (R@0.5) by 5.3 and 5.1 points over the same architecture trained without robot data (Sec.~\ref{sec:proprio}), and on a physical H2, without fine-tuning, it marks 17 and 6 times fewer background pixels as moving than that architecture while the robot turns and walks (Sec.~\ref{sec:real}).

\item We decompose the future image displacement into a computed robot-induced part and a bounded learned residual, which improves $+100$\,ms forecasts by 3.5 and 5.6 points of R@0.5 on the two simulated robots, with gains that persist in unseen scenes (Secs.~\ref{sec:proprio}, \ref{sec:generalization}, and~\ref{sec:limit}).

\item We evaluate forecasts at their true horizons and introduce PRED-R, which improves MAS forecasts by 1.1 and 1.8 mIoU at $+50$ and $+100$\,ms on real EVIMO recordings (Sec.~\ref{sec:evimo}).
\end{itemize}

\section{Related Work}
\label{sec:related}

\paragraph{Event-based motion segmentation.}
Model-based methods separate motion hypotheses through contrast maximization~\cite{gallego2018unifying,stoffregen2019motion,yamaki2025iterative}, graph cuts~\cite{zhou2023emsgc}, or multi-model fitting~\cite{lu2021cascaded}.
Learning-based methods predict IMO masks and motion cues from event representations~\cite{mitrokhin2019evimo,mitrokhin2020learning,wang2024unevimo,farah2025evlayersegnet}, and recent work exploits normal flow~\cite{hua2025normalflow,zhong2026realtime} and border ownership~\cite{hua2026border}.
MAS~\cite{pellerito2026mas} segments IMOs in real time and forecasts their masks by warping them with a predicted flow.
These methods account for camera motion from the events themselves, and none models the visible body of the robot that carries the camera.

\paragraph{Proprioceptive and egocentric motion priors.}
Inertial measurements compensate camera motion in event-based obstacle avoidance and moving-object detection~\cite{falanga2020dynamic,zhao2023imu}.
EVDodgeNet~\cite{sanket2020evdodgenet} learns IMO segmentation and flow from motion-compensated events, and Georgoulis et al.~\cite{georgoulis2024out} compensate events with estimated camera pose and depth before segmentation.
Closest to our setting, Vasco et al.~\cite{vasco2017independent} predict corner-event motion from iCub head-joint velocities and detect independent motion as deviations from it.
In egocentric perception, EventEgo3D~\cite{millerdurai2024eventego3d} predicts the wearer's body mask and 3D pose from events, NeuralDiff~\cite{tschernezki2021neuraldiff} separates the observing actor from moving objects in video, and Chen et al.~\cite{chen2026proprioceptive} learn a robot self-model from external RGB and proprioception.
None of these works renders body priors from forward kinematics for dense event segmentation or forecasts IMO masks from predicted robot motion.

\paragraph{Forecasting future motion.}
Future segmentation has been studied in video through semantic prediction~\cite{luc2017predicting} and feature warping~\cite{vsaric2020warp}.
Graber et al.~\cite{graber-2021-panopticforecasting} forecast background and objects separately and warp the background with forecast camera odometry and depth.
For event cameras, E-Motion~\cite{wu2024emotion} generates future event sequences, F3~\cite{das2026fast} learns predictive event representations, E-TIDE~\cite{sen2026etide} forecasts future event tensors, and MAS~\cite{pellerito2026mas} forecasts IMO masks by warping current predictions with learned flow.
PRED brings the decomposition of Graber et al. to a robot's event stream, where the camera motion is predicted from the robot's own history and commands, the body motion follows from forward kinematics, and only a bounded residual is learned.

\section{Method}
\label{sec:method}

Fig.~\ref{fig:overview} gives an overview of PRED, with implementation details in the supplement.

\subsection{Problem Formulation}
\label{sec:setup}

An event camera with resolution $H\times W$ produces events $e_i=(x_i,y_i,t_i,p_i)$ with pixel coordinates, timestamp, and polarity $p_i\in\{-1,+1\}$~\cite{gallego2022survey}.
The events in a window of duration $\Delta t$ ending at time $t$ form a voxel grid $\mathbf{V}_t\in\mathbb{R}^{B\times H\times W}$ with $B$ temporal bins~\cite{zhu2019unsupervised}.
The robot provides proprioceptive measurements, namely joint positions and velocities, inertial measurements, foot contacts, gait phase, and base odometry, together with its motion commands.
Let $\mathcal{I}_t$ denote the event, proprioceptive, and command histories up to $t$.
For each horizon $h\in\mathcal{H}$, with $0\in\mathcal{H}$, a model $f_\theta$ predicts $\hat{\mathbf{Y}}_{t+h}=f_{\theta}(\mathcal{I}_t,h)$, the per-pixel probabilities of the background, robot body, and IMO classes.
The horizon $h=0$ is segmentation and $h>0$ is forecasting.

\subsection{Proprioceptive Evidence}
\label{sec:proprioceptive_evidence}

\paragraph{Camera motion and geometry.}
For an earlier time $s<t$, let $\hat{\mathbf{R}}_{t\to s}\in SO(3)$ and $\hat{\mathbf{d}}_{t\to s}\in\mathbb{R}^3$ denote the estimated relative camera rotation and translation, so that $\mathbf{X}_s\approx\hat{\mathbf{R}}_{t\to s}\mathbf{X}_t+\hat{\mathbf{d}}_{t\to s}$ for a 3D point in the camera frame.
Rotation is integrated from the gyroscope of the camera-mounted inertial measurement unit (IMU); translation is obtained from forward kinematics (FK) and base odometry.

Let $\mathbf{K}\in\mathbb{R}^{3\times3}$ denote the camera intrinsics and $\mathbf{r}=\mathbf{K}^{-1}(x,y,1)^\top$ the viewing ray of a pixel $\mathbf{x}=(x,y)^\top$.
FK provides the floor plane in the camera frame, with upward unit normal $\mathbf{n}_t$ and camera height $h_t^{\mathrm{cam}}$, and a validity mask $F_t(\mathbf{x})\in\{0,1\}$ marks the pixels whose ray meets the floor within a depth limit.
The sampling warp is
\begin{align}
\mathcal{W}_{t\to s}(\mathbf{x})=
\Pi
\bigg(\mathbf{K}\Big(\hat{\mathbf{R}}_{t\to s}\mathbf{r}
-
\frac{F_t(\mathbf{x})\mathbf{n}_t^\top\mathbf{r}}{h_t^{\mathrm{cam}}}\hat{\mathbf{d}}_{t\to s}\Big)\bigg),
\label{eq:ego_warp}
\end{align}
where $\Pi(\mathbf{X})=(X_1/X_3,X_2/X_3)^\top$ denotes perspective projection.
Without valid floor depth, the warp is rotation-only and the remaining parallax is left to the network.

The ego-motion flow is $\mathbf{U}_t^{\mathrm{ego}}(\mathbf{x})=\mathbf{x}-\mathcal{W}_{t\to t-\Delta t}(\mathbf{x})$.
FK additionally provides a binary robot-body mask $S_t(\mathbf{x})\in\{0,1\}$ and a self-motion flow $\mathbf{U}_t^{\mathrm{self}}$ on it, estimated from the displacement of the nearest projected link point.
The geometric representation $\mathbf{G}_t\in\mathbb{R}^{6\times H\times W}$ comprises the flows $\mathbf{U}_t^{\mathrm{ego}}$ and $\mathbf{U}_t^{\mathrm{self}}$ and the masks $F_t$ and $S_t$.

\paragraph{Motion-compensated events.}
We divide each event window into $M=2B$ subintervals with polarity-specific count maps $C_m^{\pm}(\mathbf{x})$ and align them to time $t$ by backward sampling at the center time $s_m$ of each subinterval,
$\tilde{C}_m^{\pm}(\mathbf{x})=C_m^{\pm}\big(\mathcal{W}_{t\to s_m}(\mathbf{x})\big)$.
The aligned counts yield a compensated voxel grid $\mathbf{V}_t^{\mathrm{comp}}\in\mathbb{R}^{B\times H\times W}$, an event-count map $\mathbf{N}_t$, a count-weighted mean-time map $\mathbf{T}_t$, and a temporal residual map $\mathbf{Z}_t$ that compares the event counts of the first and second halves of the compensated window.
Together with $\mathbf{G}_t$, these maps form the proprioceptive evidence $\mathbf{A}_t\in\mathbb{R}^{(B+9)\times H\times W}$, which is provided to the segmentation network alongside the original, uncompensated voxel grid $\mathbf{V}_t$.

\subsection{Proprioception-Aware Segmentation}
\label{sec:segmentation}

We build on the pretrained recurrent segmentation backbone of MAS~\cite{pellerito2026mas} and add two zero-initialized pathways for proprioceptive conditioning, so that training starts from the pretrained events-only behavior.

\paragraph{Proprioceptive conditioning.}
The raw event voxel grid $\mathbf{V}_t$ enters the MAS encoder, while a zero-initialized convolution projects $\mathbf{A}_t$ and adds it to the first encoder layer before activation.
A robot-state vector $\boldsymbol{\eta}_t\in\mathbb{R}^9$, containing gait phase, support and foot-contact flags, camera angular velocity, and IMU acceleration magnitude, modulates the bottleneck features $\boldsymbol{\phi}_t$ through feature-wise linear modulation (FiLM)~\cite{perez2018film}, $\tilde{\boldsymbol{\phi}}_t=\big(1+\boldsymbol{\gamma}(\boldsymbol{\eta}_t)\big)\odot\boldsymbol{\phi}_t+\boldsymbol{\beta}(\boldsymbol{\eta}_t)$, initialized as the identity.

\paragraph{Three-class segmentation.}
We retain the original MAS mask logit $d_t(\mathbf{x})$ for non-background prediction and introduce an additional logit $e_t(\mathbf{x})$, computed from the final decoder features and $d_t(\mathbf{x})$, to distinguish IMOs from the robot body.
The three-class probabilities are
\begin{align}
\hat{\mathbf{Y}}_t(\mathbf{x})
=
\begin{bmatrix}
1-\sigma(d_t(\mathbf{x}))\\
\sigma(d_t(\mathbf{x}))(1-\sigma(e_t(\mathbf{x})))\\
\sigma(d_t(\mathbf{x}))\sigma(e_t(\mathbf{x}))
\end{bmatrix},
\label{eq:segmentation_probs}
\end{align}
where $\sigma$ denotes the sigmoid function.
The segmentation loss $\mathcal{L}_{\mathrm{seg}}$ combines label-smoothed binary cross-entropy (BCE) on $d_t$, foreground-masked and class-weighted BCE on $e_t$, and a soft Dice loss on the IMO probability.

\paragraph{Modality dropout.}
During training, we zero all robot-derived inputs ($\mathbf{A}_t$, $\boldsymbol{\eta}_t$, and the robot-induced displacement used for forecasting) for an entire clip with probability $p_{\mathrm{drop}}$, so that the model tolerates missing proprioception.

\subsection{Forecasting by Decomposition}
\label{sec:forecast}

For each prediction horizon $h\in\mathcal{H}$ with $h>0$, PRED decomposes the future image displacement into a computed robot-induced component and a learned residual.

\paragraph{Camera-motion prediction.}
A gated recurrent unit (GRU) predicts future camera motion from past proprioception and the current motion command.
Let $\boldsymbol{\xi}_h\in\mathbb{R}^6$ represent the relative camera rotation (as a rotation vector) and translation from $t$ to $t+h$, expressed in the camera frame at $t$.
The GRU predicts a residual $\boldsymbol{\mu}_h\in\mathbb{R}^6$, with its log-variance, on a constant-velocity estimate $\boldsymbol{\xi}_h^{\mathrm{CV}}$ as
$\hat{\boldsymbol{\xi}}_h=\boldsymbol{\xi}_h^{\mathrm{CV}}+\rho\boldsymbol{\mu}_h$,
with a fixed scale $\rho$.
The predictor is trained with a Gaussian negative log-likelihood $\mathcal{L}_{\mathrm{cam}}$ on simulated ground-truth camera motion.
The forecaster never receives camera motion from a predictor fitted to the same sequence, using out-of-fold predictions (two folds by sequence) in training.

\paragraph{Computed robot displacement.}
The predicted motion $\hat{\boldsymbol{\xi}}_h$ determines the relative rotation $\hat{\mathbf{R}}_{t+h\to t}$ and translation $\hat{\mathbf{d}}_{t+h\to t}$ from the predicted future camera frame to the current one.
Applying Eq.~\eqref{eq:ego_warp} with the floor plane propagated into the predicted frame 
yields the ego-motion sampling offset $\mathbf{D}_h^{\mathrm{ego}}(\mathbf{x})=\mathcal{W}_{t+h\to t}(\mathbf{x})-\mathbf{x}$.
For the robot body, we extrapolate the joint configuration as $\hat{\mathbf{q}}_{t+h}=\mathbf{q}_t+h\dot{\mathbf{q}}_t$ and use FK to compute the self-motion offset $\mathbf{D}_h^{\mathrm{self}}$ as the current projection minus the predicted projection of the nearest robot-link point.
A body gate $\alpha_h(\mathbf{x})\in[0,1]$, obtained by sampling $S_t$ at $\mathbf{x}+\mathbf{D}_h^{\mathrm{self}}(\mathbf{x})$ within a fixed radius of the nearest predicted link projection, blends the two offsets as
\begin{align}
\mathbf{D}_h^{\mathrm{robot}}(\mathbf{x})
\!\!=\!\!
\alpha_h(\mathbf{x})\mathbf{D}_h^{\mathrm{self}}(\mathbf{x})
\!\!+\!\!
\big(1-\alpha_h(\mathbf{x})\big)\mathbf{D}_h^{\mathrm{ego}}(\mathbf{x}).
\label{eq:robot_displacement}
\end{align}
\paragraph{Learned residual and forecasting.}
A horizon-conditioned head predicts a residual sampling offset $\boldsymbol{\psi}_t(\mathbf{x},h)\in\mathbb{R}^2$ from the detached segmentation features, bounded by $v_{\max}h$ per coordinate, where $v_{\max}$ is a fixed velocity limit.
Let $\mathbf{l}_t(\mathbf{x})=[d_t(\mathbf{x}),e_t(\mathbf{x})]^\top$ denote the current segmentation logits, also detached, and $\mathcal{S}(\mathbf{l},\mathbf{u})$ bilinear sampling at coordinate $\mathbf{u}$.
The future logits are
\begin{align}
\hat{\mathbf{l}}_{t+h}(\mathbf{x})
=
\mathcal{S}\big(
\mathbf{l}_t,
\mathbf{x}
+
\mathbf{D}_h^{\mathrm{robot}}(\mathbf{x})
+
\boldsymbol{\psi}_t(\mathbf{x},h)
\big).
\label{eq:forecast_logits}
\end{align}
Out-of-bounds samples are assigned background values.
The future class probabilities $\hat{\mathbf{Y}}_{t+h}$ follow Eq.~\eqref{eq:segmentation_probs} and are supervised using an unweighted cross-entropy and Dice forecasting loss $\mathcal{L}_{\mathrm{fc}}$.
Only the learned residual is bounded. Without robot data, $\mathbf{D}_h^{\mathrm{robot}}=\mathbf{0}$ and the whole displacement is subject to this bound, a case we examine in Sec.~\ref{sec:limit}.

\subsection{Forecasting without a Robot}
\label{sec:robot_free}

EVIMO~\cite{mitrokhin2019evimo} has no robot, so we test the forecasting step there with a robot-free variant, PRED-R.
A frozen MAS segmenter~\cite{pellerito2026mas} provides the current binary IMO mask and its connected components, so the segmentation at $h=0$ is identical to MAS.
The camera part of the displacement is a rotation under constant angular velocity, $\hat{\mathbf{R}}_{t+h\to t}=\exp(h[\tilde{\boldsymbol{\omega}}_t]_\times)$, where the causal gyroscope signal $\tilde{\boldsymbol{\omega}}_t$ is synthesized from past EVIMO motion-capture poses with simulated bias, noise, and latency.
Each component is warped by this rotation and then translated by the mean over that component of a residual displacement field, which a lightweight U-Net predicts from past IMO probabilities, event-count and timing features, the rotation-induced flow, and the horizon.
The translations are supervised with a Huber loss against rotation-compensated centroid displacements of the ground-truth instance masks, and PRED-R requires no scene depth.

\section{Experiments}
\label{sec:experiments}

\subsection{Setup}
\label{sec:setup-exp}
We summarize the setup here, and the supplement gives the event model, the motion categories, the training recipe, the look-ahead test, and the labelling of the physical recordings.

\begin{figure}[t]
  \centering
  \includegraphics[width=\linewidth,trim=165bp 234bp 159bp 98bp,clip]{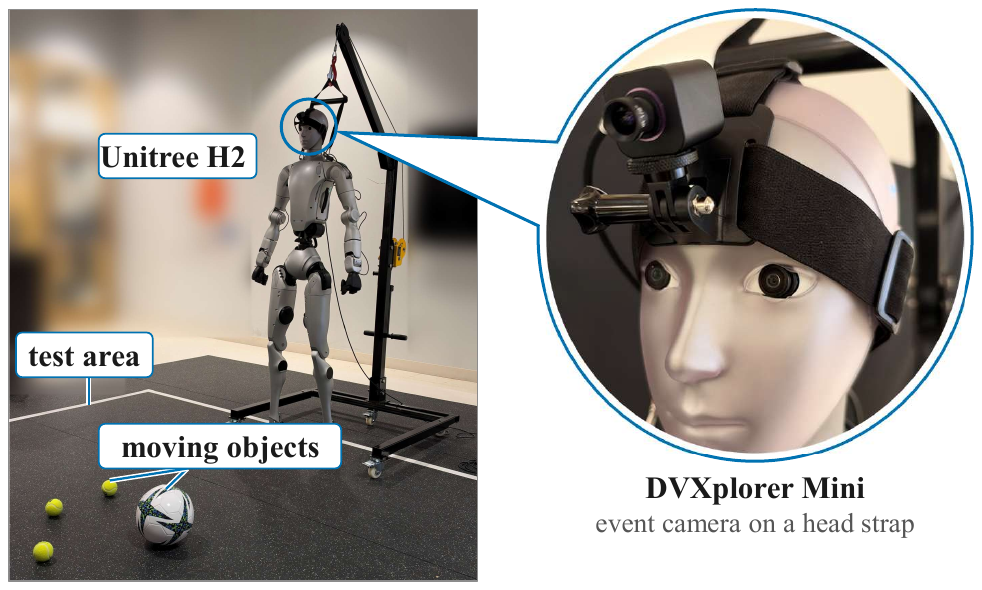}
  \caption{\textbf{Physical setup.} A Unitree H2 carries a DVXplorer Mini event camera on a head strap and stands, turns, or walks in the taped area while balls move through its view.}
  \label{fig:setup}
\end{figure}

\paragraph{Datasets.}
We build simulated benchmarks with a forehead-mounted event camera on Unitree H2 and G1 humanoids in MuJoCo~\cite{todorov2012mujoco}.
Events are generated from 1\,kHz renders by a pixel model in the style of v2e~\cite{hu2021v2e}, whose noise, hot-pixel, refractory, and readout parameters are fitted to recordings of a real DVXplorer Mini on the H2 head. %
The benchmarks contain 330 (H2) and 224 (G1) sequences over 28 room layouts, with up to four simultaneous IMOs that cause 14.9\% and 22.5\% of the events. %
We test on 126 (H2) and 84 (G1) sequences with new random seeds in the training layouts and on 72 and 42 held-out sequences with unseen layouts and textures.
For real handheld data, we use the 21 official EVIMO~\cite{mitrokhin2019evimo} test sequences, which contain no robot signals, so only PRED-R applies there.
On a physical H2 (Fig.~\ref{fig:setup}), the same camera is strapped to the forehead and recorded with the robot state while a football is rolled or thrown and a person walks through its view, with 1,293 labelled windows. %

\paragraph{Protocol and metrics.}
A forecast made at time $t$ is scored against the ground truth at $t+h$ for $h\in\{0,50,100\}$\,ms, with robot inputs computed from samples up to $t$.
Two look-aheads remain. At test time the simulated camera-mount wobble leads the torso motion by about 10\,ms. In a test with a causal wobble on a 42-sequence subset of the H2 test set, PRED loses 0.9 R@0.5 and 0.6 mIoU at $+100$\,ms (a conservative estimate), and its R@0.5 gain over Twin stays significant ($+3.1^{*}$ instead of $+4.0^{*}$). The training inputs of PRED were generated with longer look-ahead, such as a gait phase tied to the next touchdown. %
Every method predicts a three-class map (background, robot body, and IMO) at each horizon.
We report the mean intersection over union (mIoU) over these classes on the humanoid benchmarks and over two classes on EVIMO, so mIoU is not comparable between them.
We also report R@0.5, the percentage of ground-truth IMO instances matched one-to-one with predicted connected components at IoU above 0.5.
Rows pool three training seeds. Differences are paired over test sequences and computed before rounding, and an asterisk marks a 95\% bootstrap confidence interval that excludes zero.

\paragraph{Baselines.}
Our primary control is an events-only twin (\emph{Twin}), which matches PRED in architecture, training data, recipe, and seeds but receives no robot inputs.
We also train a three-class \emph{MAS-style} network initialized from the released MAS checkpoint~\cite{pellerito2026mas}, which keeps the forecast head and training recipe of MAS where Twin uses those of PRED, and an events-only \emph{ConvGRU}.
Without retraining, the released checkpoint does not transfer (8.4 R@0.5 on the H2 at $+0$\,ms). %
\emph{PRED (zeroed)} is PRED with its robot inputs set to zero at test time.
\emph{Classical} uses the same robot inputs without a learned segmenter. It thresholds the motion-compensated events in the spirit of~\cite{falanga2020dynamic}, takes the body mask from FK, and forecasts with the computed robot displacement plus a constant velocity per object.
The unranked \emph{Ground-truth copy} is the ground-truth current three-class map copied forward.

\paragraph{Implementation.}
We use 50\,ms event windows every 25\,ms at $320\times240$ resolution and bound the learned residual to 5 and 10 pixels at $+50$ and $+100$\,ms.
Models are trained with AdamW~\cite{loshchilov2019decoupledweightdecayregularization}, and PRED-R is trained on the official EVIMO training split.
On an NVIDIA RTX PRO 6000 Blackwell Max-Q GPU, PRED takes about 12--14\,ms per window, including proprioceptive rendering and event binning.
\subsection{Simulated Humanoids}
\label{sec:proprio}

\begin{table}[t]
\centering
\small
\setlength{\tabcolsep}{0pt}
\begin{tabular*}{\linewidth}{@{\extracolsep{\fill}}lcccc@{}}
\toprule
Method & Proprio. & $+0$\,ms & $+50$\,ms & $+100$\,ms \\
\midrule
\multicolumn{5}{@{}l}{\textit{Unitree H2}}\\
ConvGRU & no & 57.6 / 43.6 & 50.1 / 22.6 & 44.3 / 14.0 \\
MAS-style~\cite{pellerito2026mas} & no & 68.8 / 44.7 & 63.7 / 31.3 & 54.6 / 19.3 \\
Twin & no & \underline{78.6 / 57.1} & \underline{64.9 / 32.8} & \underline{55.8 / 21.0} \\
Classical & yes & 46.4 / 16.2 & 43.6 / 11.0 & 38.8 / 7.6 \\
PRED (zeroed) & zeroed & 74.5 / 56.3 & 62.4 / 31.8 & 54.0 / 20.0 \\
PRED & yes & \textbf{81.8 / 62.4} & \textbf{69.8 / 38.2} & \textbf{59.2 / 24.5} \\
\midrule
\textit{Ground-truth copy} & -- & -- &   %
  \textit{69.1 / 37.1} & \textit{56.9 / 20.3} \\
\midrule
\multicolumn{5}{@{}l}{\textit{Unitree G1}}\\
MAS-style~\cite{pellerito2026mas} & no & 60.3 / 47.1 & 57.3 / 37.1 & 50.2 / 24.2 \\
Twin & no & \underline{76.1 / 60.6} & \underline{62.9 / 38.3} & \underline{53.6 / 24.5} \\
PRED (zeroed) & zeroed & 73.5 / 59.4 & 61.4 / 37.8 & 52.7 / 24.3 \\
PRED & yes & \textbf{79.7 / 65.7} & \textbf{68.3 / 45.7} & \textbf{57.6 / 30.0} \\
\midrule
\textit{Ground-truth copy} & -- & -- & \textit{67.6 / 43.6} & \textit{55.2 / 27.4} \\
\bottomrule
\end{tabular*}
\caption{\textbf{Unitree H2 and G1 in simulation.} Three-class mIoU / R@0.5 on test sequences in the training layouts. Best per robot in bold, second best underlined, italic rows unranked.}
\label{tab:h2}
\end{table}

\begin{figure*}[t]
  \centering
  \includegraphics[width=\linewidth]{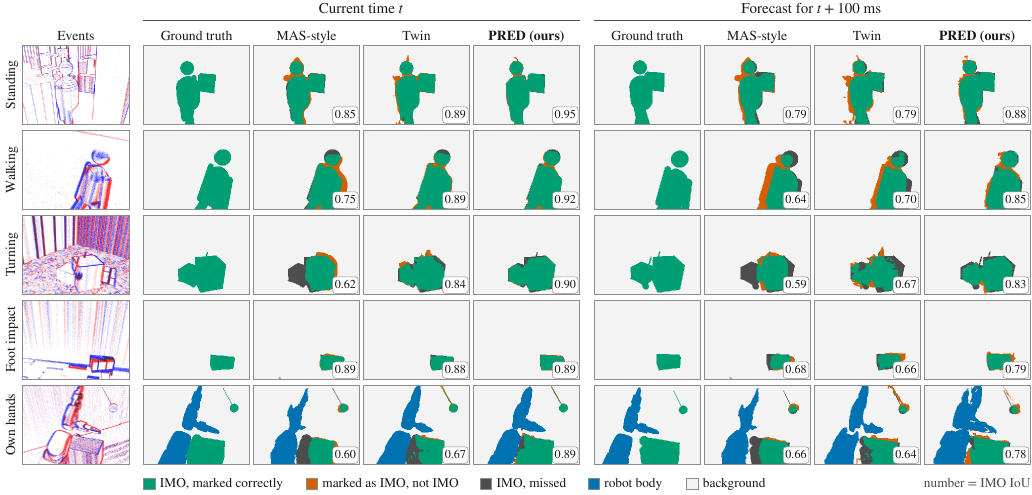}
  \caption{\textbf{Qualitative results on the simulated H2.} One window per motion regime, with the events of the last 25\,ms, then the ground truth and the three methods at the current time $t$ and forecast for $t+100$\,ms. Method panels show correct, wrong, and missed IMO pixels and the IMO IoU of the window. Windows are taken by a fixed rule among those in which both baselines score at least their median IoU, at a large gain of PRED over the better baseline at $+100$\,ms, so they illustrate the gain and are not typical.}
  \label{fig:qualitative}
\end{figure*}

Tab.~\ref{tab:h2} compares PRED with the baselines in the training layouts, with further results in the supplement.

\paragraph{Segmentation.}
At $+0$\,ms PRED is the best method on both robots.
Over Twin, which differs only in the robot inputs, it gains $+3.2^{*}$ mIoU and $+5.3^{*}$ R@0.5 on the H2 and $+3.6^{*}$ and $+5.1^{*}$ on the G1.
On the H2, most of this gain comes from the IMO class ($+7.8^{*}$ IoU), while robot-body IoU is similar for both networks.
With its robot inputs set to zero, PRED falls below Twin, so the trained model relies on them.

\paragraph{Forecasting.}
PRED remains the best method at $+50$ and $+100$\,ms.
At $+100$\,ms it gains $+3.4^{*}$ mIoU and $+3.5^{*}$ R@0.5 over Twin on the H2 and $+4.0^{*}$ and $+5.6^{*}$ on the G1, and the gains at $+50$\,ms are larger.
The robot-body class accounts for 37\% of the mIoU gain at $+100$\,ms on the H2, a larger share than at the current time.
Twin is 9.8 mIoU above MAS-style at the current time but only 1.2 above it at $+100$\,ms on the H2, so the forecasting gap to MAS-style comes mostly from the robot data.
At this horizon PRED also exceeds the ground-truth current mask copied forward ($+2.4^{*}$ mIoU and $+4.2^{*}$ R@0.5 on the H2), and its forecast is $8.3^{*}$ R@0.5 above a copy of its own current mask, whereas the MAS-style forecast is no better than its copy.

\paragraph{Two robots.}
R@0.5 is higher on the G1 than on the H2 for PRED, Twin, and MAS-style, consistent with closer IMOs and slower camera rotation in the G1 test set, so we compare methods within each benchmark.

\paragraph{Qualitative results.}
Fig.~\ref{fig:qualitative} shows one window per motion regime, selected by the rule in its caption, so it illustrates the gain and is not evidence for it.
In these windows the forecast of PRED has the highest IMO IoU, and in the standing, walking, and turning rows it marks fewer pixels outside the object than both baselines, while all forecasts stay coarse.
In the foot-impact and own-hands rows it marks slightly more such pixels than Twin, and its lead comes from covering more of the object.

\subsection{Unseen Scenes and Motion Regimes}
\label{sec:generalization}

\begin{table}[t]
\centering
\small
\setlength{\tabcolsep}{0pt}
\begin{tabular*}{\linewidth}{@{\extracolsep{\fill}}lcccc@{}}
\toprule
 & \multicolumn{2}{c}{H2} & \multicolumn{2}{c}{G1} \\
\cmidrule{2-3}\cmidrule{4-5}
Twin\,/\,PRED & $+50$\,ms & $+100$\,ms & $+50$\,ms & $+100$\,ms \\
\midrule
Training layouts & 32.8\,/\,38.2$^{*}$ & 21.0\,/\,24.5$^{*}$ & 38.3\,/\,45.7$^{*}$ & 24.5\,/\,30.0$^{*}$ \\
Held-out scenes & 34.0\,/\,39.9$^{*}$ & 21.8\,/\,25.0$^{*}$ & 36.6\,/\,43.1$^{*}$ & 23.6\,/\,29.8$^{*}$ \\
\midrule
Standing & 45.7\,/\,51.9$^{*}$ & 32.5\,/\,38.5$^{*}$ & 44.4\,/\,50.9$^{*}$ & 30.7\,/\,36.4$^{*}$ \\
Walking & 29.6\,/\,34.9$^{*}$ & 18.2\,/\,22.3$^{*}$ & 34.2\,/\,43.0$^{*}$ & 21.1\,/\,27.0$^{*}$ \\
Turning & 25.8\,/\,30.6$^{*}$ & 14.5\,/\,15.7\phantom{$^{*}$} & 37.2\,/\,43.4$^{*}$ & 22.0\,/\,27.0$^{*}$ \\
Foot impacts & 23.8\,/\,28.6$^{*}$ & 15.5\,/\,16.7\phantom{$^{*}$} & 32.5\,/\,41.6$^{*}$ & 19.9\,/\,24.8$^{*}$ \\
Arm gestures & 20.6\,/\,25.9$^{*}$ & 10.3\,/\,12.7$^{*}$ & 33.5\,/\,39.3$^{*}$ & 19.4\,/\,25.0$^{*}$ \\
Hands in view & 20.5\,/\,25.6$^{*}$ & 10.3\,/\,12.6$^{*}$ & 33.6\,/\,39.3$^{*}$ & 19.2\,/\,25.4$^{*}$ \\
\bottomrule
\end{tabular*}
\caption{\textbf{Twin and PRED by test set and motion regime in simulation.} R@0.5 of Twin\,/\,PRED.}
\label{tab:generalization}
\end{table}

On held-out scenes (Tab.~\ref{tab:generalization}, top), PRED gains $+5.8^{*}$ and $+3.2^{*}$ R@0.5 over Twin at $+50$ and $+100$\,ms on the H2 and $+6.5^{*}$ and $+6.2^{*}$ on the G1.
The mIoU gains and the gaps to MAS-style and PRED (zeroed) are also significant.

Across six motion regimes on the training layouts (Tab.~\ref{tab:generalization}, bottom), the gain is significant in every regime on both robots at $+0$ and $+50$\,ms, in R@0.5 and in mIoU. %
At $+100$\,ms the mIoU gain remains significant in every regime, but the R@0.5 gain on the H2 is not significant at turns and foot impacts, where Twin and PRED are near 15\%, the level of copying the ground-truth current mask.
On held-out scenes, the R@0.5 gain at $+100$\,ms is likewise not significant at turns and foot impacts on the H2, nor with the hands in view on either robot or with arm gestures on the G1. %

\begin{figure*}[t]
  \centering
  \includegraphics[width=0.98\linewidth, trim=3bp 177bp 0bp 87bp, clip]{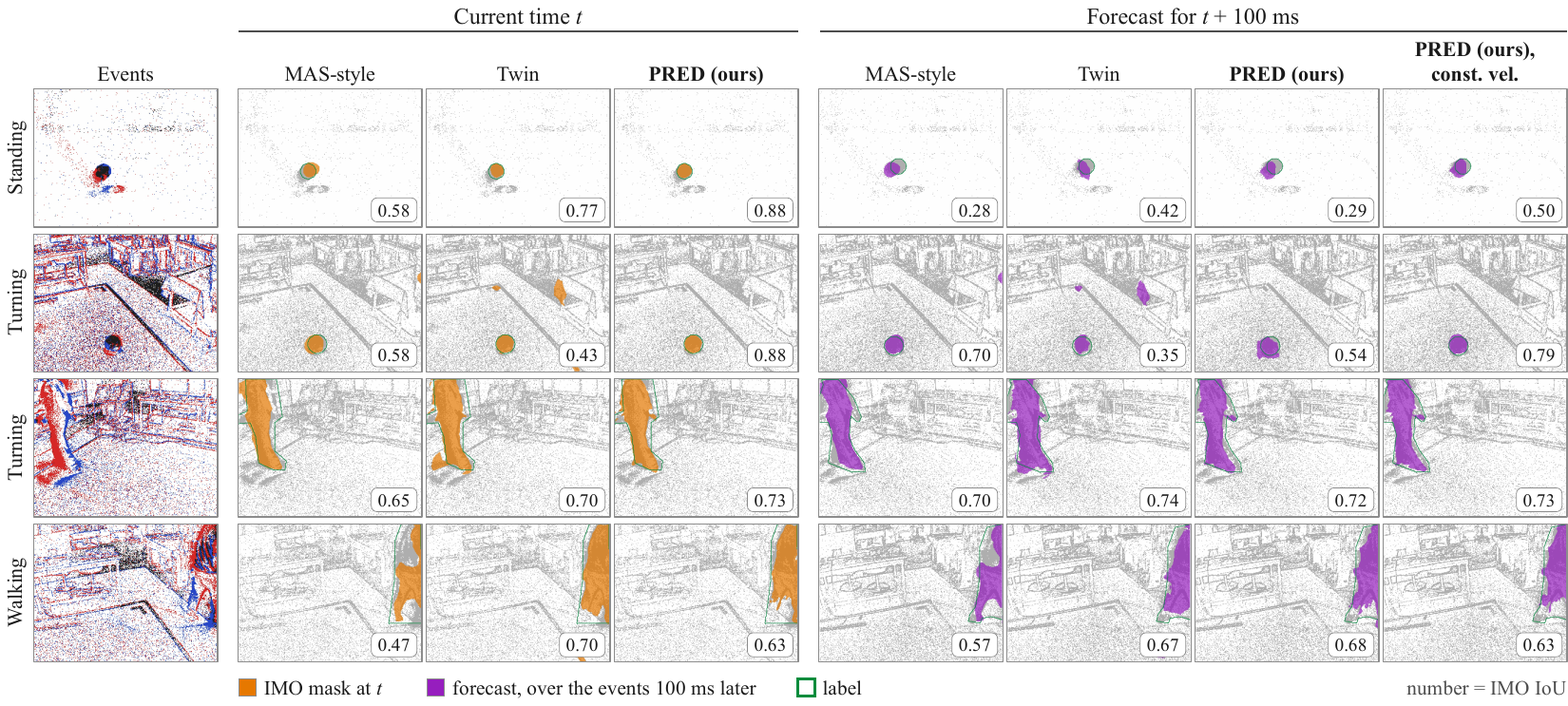}
  \caption{\textbf{Selected examples on the physical H2.} Football (top) and person (bottom) windows chosen by hand, all models trained in simulation only. In the second row Twin marks parts of the static scene as IMO and PRED does not, while in the last row PRED misses part of the close person. The last column replaces PRED's camera-motion predictor with constant-velocity extrapolation of the measured motion.}
  \label{fig:real_robot}
\end{figure*}

\subsection{Sources of the Gains}
\label{sec:limit}

\begin{table}[t]
\centering
\footnotesize
\setlength{\tabcolsep}{2.5pt}
\begin{tabular}{@{}lccc@{}}
\toprule
Variant & $+0$\,ms & $+50$\,ms & $+100$\,ms \\
\midrule
\multicolumn{4}{@{}l}{\textit{(a) Test-time changes to the forecast}}\\
PRED & 81.8 / 62.4 & 69.8 / 38.2 & 59.2 / 24.5 \\
Constant-velocity camera motion & -- & 68.2 / 33.3 & 57.3 / 19.4 \\
Zero camera motion & -- & 69.2 / 34.6 & 58.6 / 21.9 \\
No robot displacement & -- & 66.1 / 34.6 & 56.4 / 21.9 \\
\textit{Oracle, true future camera motion} & -- & \textit{71.0 / 41.5} & \textit{62.4 / 27.2} \\
\midrule
\multicolumn{4}{@{}l}{\textit{(b) Larger residual bound}}\\
PRED & 81.8 / 62.4 & 70.1 / 39.5 & 59.1 / 24.9 \\
Twin & 78.6 / 57.1 & 66.2 / 33.7 & 56.6 / 20.9 \\
\midrule
\multicolumn{4}{@{}l}{\textit{(c) Component removed, model retrained}}\\
PRED & 81.8 / 62.4 & 69.8 / 38.2 & 59.2 / 24.5 \\
Without compensated events & 78.5 / 57.2 & 67.9 / 34.6 & 57.8 / 21.6 \\
Without geometric channels & 82.0 / 61.8 & 69.1 / 37.6 & 58.5 / 23.6 \\
Without FiLM robot state & 81.9 / 64.1 & 70.0 / 39.0 & 59.4 / 24.9 \\
\bottomrule
\end{tabular}
\caption{\textbf{Analysis on the simulated H2}, training layouts, mIoU / R@0.5. (a) changes one term of Eq.~\eqref{eq:forecast_logits} at test time. (b) retrains both forecast heads with a six times larger residual bound, and PRED's camera-motion predictor on causal inputs.}
\label{tab:limit}
\end{table}

\paragraph{Forecast terms.}
In Tab.~\ref{tab:limit}(a), at $+100$\,ms, constant-velocity camera extrapolation costs $5.1^{*}$ R@0.5, more than zero camera motion ($2.7^{*}$), as its mean rotation error exceeds the rotation itself (4.5 against 3.9 degrees).
Removing the computed robot displacement costs $2.9^{*}$ mIoU and $2.6^{*}$ R@0.5.
With the true future camera motion, R@0.5 rises by $2.7^{*}$, so the camera-motion predictor remains one source of error.

\paragraph{Residual bound.}
Twin can move a mask only by its bounded residual, while 73.8\% of the ground-truth instances move by more than 10 pixels along an axis within 100\,ms. %
With the forecast heads of both models retrained under a six times larger bound (Tab.~\ref{tab:limit}(b)), Twin gains 0.8 mIoU but no R@0.5 at $+100$\,ms (21.0 to 20.9), and PRED still leads it by $+2.5^{*}$ mIoU and $+4.0^{*}$ R@0.5, a gap that persists on held-out scenes ($+1.9^{*}$ and $+4.4^{*}$).
A larger residual range alone therefore does not close the gap.

\paragraph{Components.}
Retraining without the motion-compensated event channels costs $5.2^{*}$ R@0.5 at $+0$\,ms and $2.9^{*}$ at $+100$\,ms and brings the current segmentation down to the level of Twin (Tab.~\ref{tab:limit}(c)).
Removing the geometric channels or the FiLM robot state has no effect that we can separate from the variation between training seeds, so we cannot show a separate benefit of either and keep both because the model was fixed before the ablations. %
Motion-compensated events thus matter most for the current segmentation, and the computed robot displacement adds to the forecast.

\paragraph{Sensor noise.}
The camera-motion predictor reads recent joint velocities, and with white noise of 0.07\,rad/s added to them at test time PRED falls $4.5^{*}$ R@0.5 below Twin at $+100$\,ms.
Retraining only this predictor with noise keeps the lead at every level up to 0.14\,rad/s ($+3.3^{*}$ to $+3.9^{*}$ R@0.5) at no cost on clean input. %
On our physical H2 the measured joint-velocity noise is 0.004 to 0.025\,rad/s, a range in which the lead of the original predictor shrinks (to $+1.0$ R@0.5, not significant, at 0.03\,rad/s) and that of the noise-trained predictor does not.
The recordings of Sec.~\ref{sec:real} use the original predictor, which fails there for another reason.

\subsection{Physical Humanoid}
\label{sec:real}

We run the models of Sec.~\ref{sec:proprio}, trained in simulation only and not fine-tuned, on recordings of the physical H2, with the robot state from the onboard sensors.
The robot stands, turns in place, and walks while a football is rolled or thrown through its view and a person fetches it, and we label 1,293 windows (Tab.~\ref{tab:real}, Fig.~\ref{fig:real_robot}).
The supplement gives the forecast table, tennis-ball recordings, and failure cases.

\paragraph{False alarms.}
With no moving object in view, PRED labels 0.16\% of the pixels as IMO while the robot turns and 0.66\% while it walks, a factor of 17 and 6 below Twin.
On the labelled windows its precision is 83.4\% against 55.7\% for Twin, and its pixel-pooled IoU is the highest.
With the robot inputs set to zero the false marks return (2.06\% and 2.92\%), so the gain comes from these inputs.

\paragraph{Objects.}
The football is segmented equally well by PRED and Twin (62.9 against 63.0 IoU).
PRED segments the person worse, by 4.1 IoU points overall and 10.8 when the robot walks, where it marks less of the person (lower recall).

\paragraph{Forecasting.}
The forecast of PRED as trained does not transfer to the robot.
Its camera-motion predictor (the original one, not the noise-trained one) is biased because the joint angles lie outside its training range, a failure other than the noise of Sec.~\ref{sec:limit}, and the football forecast at $+100$\,ms reaches 20.0 IoU, below a copy of the current mask (21.4) and below Twin (33.6).
After this failure we replaced the predictor by a constant-velocity extrapolation of the measured camera motion (\emph{PRED, const.\ vel.}), which reaches 34.0 IoU, 12.6 points above the copy (95\% interval $[10.5, 14.6]$), and matches Twin without exceeding it.
For the person no method improves on a copy by more than 2 points.
No method forecasts a football that moves more than 20 pixels in 50\,ms (one hit in 25 cases), or a tennis ball of about 7 pixels while the robot turns (R@0.5 below 5\%).
On hardware, the benefit of robot inputs is thus shown for the current segmentation and for forecasting only in simulation.

\begin{table}[t]
\centering
\footnotesize
\setlength{\tabcolsep}{0pt}
\begin{tabular*}{\linewidth}{@{\extracolsep{\fill}}lcccc@{}}
\toprule
 & False marks $\downarrow$ & All objects & Football & Person \\
Method & turn / walk & Prec. / IoU & IoU / R@0.5 & IoU / R@0.5 \\
\midrule
MAS-style~\cite{pellerito2026mas} & \underline{1.54 / 2.57} & \underline{61.1} / 32.5 & 42.7 / 35.6 & 34.0 / 24.2 \\
Twin & 2.72 / 4.21 & 55.7 / \underline{36.5} & \underline{63.0 / 82.1} & \textbf{43.5 / 42.4} \\
PRED (zeroed) & 2.06 / 2.92 & 59.3 / 32.7 & \textbf{63.5 / 83.1} & 34.7 / 27.4 \\
PRED & \textbf{0.16 / 0.66} & \textbf{83.4 / 43.5} & 62.9 / 81.3 & \underline{39.4 / 40.0} \\
\bottomrule
\end{tabular*}
\caption{\textbf{Physical H2, segmentation at $+0$\,ms.} False marks are the percentage of pixels labelled IMO with no object in view. Other columns use 1,293 labelled windows, pixel-pooled for all objects. Best in bold, second best underlined.}
\label{tab:real}
\end{table}

\subsection{Real Handheld Data}
\label{sec:evimo}

On EVIMO, every method in Tab.~\ref{tab:evimo} starts from the same frozen MAS mask (79.3 mIoU and 67.1 R@0.5 at $+0$\,ms) and differs only in how the mask is carried to the future.

\paragraph{True-horizon evaluation.}
With the released MAS code and checkpoint~\cite{pellerito2026mas}, we reproduce the reported mIoU (78.8 against 78.05) when each forecast is scored against the next annotation $t_1$, a median 27.8\,ms ahead. %
We therefore report $t_1$ and add true horizons of $+50$ and $+100$\,ms.
In our runs, the output of the released checkpoint changes in fewer than 0.03\% of the pixels when the requested horizon goes from 0 to 100\,ms, so at $+50$ and $+100$\,ms it scores the same as a copy of its current mask.
All rows of Tab.~\ref{tab:evimo} are our evaluations with one metric implementation, which does not reproduce the reported R@0.5 (details in the supplement).

\paragraph{PRED-R.}
At $t_1$ no forecaster built on the MAS mask improves on it, and PRED-R loses $0.8^{*}$ mIoU.
At $+50$ and $+100$\,ms PRED-R is the best causal method, with $+1.1^{*}$ and $+1.8^{*}$ mIoU and $+4.4^{*}$ and $+2.9^{*}$ R@0.5 over MAS, and at $+100$\,ms it is $1.5^{*}$ mIoU above the classical ego-warp with per-object constant velocity.
Its camera-rotation input is synthesized from the motion-capture pose up to the current time, which a handheld camera alone would not have, but without any camera motion PRED-R scores the same (67.6 mIoU at $+100$\,ms), so the gain comes from the learned object displacement.
With a noisy version of the recorded future camera pose, a stand-in for motion that a robot plans, the gain over MAS at $+100$\,ms grows to $+3.1^{*}$ mIoU and $+7.5^{*}$ R@0.5, but this row is not causal.

\begin{table}[t]
\centering
\footnotesize
\setlength{\tabcolsep}{2.5pt}
\begin{tabular}{@{}lccc@{}}
\toprule
Method & $t_1$ & $+50$\,ms & $+100$\,ms \\
\midrule
MAS, released checkpoint & \textbf{78.8 / 66.4} & 72.6 / 46.8 & 65.9 / 31.0 \\
Copy of the current mask & \textbf{78.8 / 66.4} & 72.6 / 46.8 & 65.9 / 31.0 \\
Object constant velocity & \underline{78.3 / 65.1} & 72.8 / 47.7 & 66.4 / 32.3 \\
Ego-warp + constant velocity & 77.3 / 62.0 & 72.0 / 45.7 & 66.1 / 31.7 \\
PRED-R, no camera motion & 77.9 / \underline{65.1} & \underline{73.6 / 51.1} & \underline{67.6 / 33.8} \\
PRED-R & 78.0 / 64.9 & \textbf{73.7 / 51.2} & \textbf{67.6 / 33.9} \\
\midrule
\textit{PRED-R, noisy future pose} & \textit{78.1 / 65.0} & \textit{74.2 / 52.8} & \textit{69.0 / 38.5} \\
\bottomrule
\end{tabular}
\caption{\textbf{EVIMO, events from a handheld camera.} Two-class mIoU / R@0.5. $t_1$ is the next annotation, and $+50$ and $+100$\,ms use the nearest one. Best causal method in bold, second best underlined, ranked before rounding. The last row is not causal.}
\label{tab:evimo}
\end{table}

\section{Conclusion}
\label{sec:conclusion}
An event camera on a moving body should not have to rediscover the body's own motion.
PRED lets proprioception explain the events the robot causes, so the network learns only what remains, objects that move on their own.
On two simulated humanoids, it improves object recall over its events-only twin by 5.3 and 5.1 points for segmentation and by 3.5 and 5.6 points for 100\,ms forecasts.
On a physical H2, without fine-tuning, it marks 17 and 6 times fewer background pixels as moving than this twin while the robot turns and walks, and on real handheld data its forecasting step adds 1.8 mIoU to a state-of-the-art segmenter at 100\,ms.

\paragraph{Limitations.}
Our robot comparisons use one simulator and one event model, and the handheld data test only the forecasting step.
On the physical robot the gain is in false alarms only.
The camera-motion predictor did not transfer, a close person is segmented worse, and no method forecasts a small or fast ball.
The simulated mount wobble leads the torso motion by about 10\,ms at test time, and the training inputs use longer look-ahead (Sec.~\ref{sec:setup-exp}).
At 100\,ms the recall gain is not significant at turns and foot impacts on the H2, and the forecast lead over Twin shrinks under joint-velocity noise unless the camera-motion predictor is trained with noise.

\section*{Acknowledgement}
\label{sec:Acknowledgement}
This work was supported by the National Science Foundation, United States [grant numbers 2434519, 2543603].
\section*{LLM Usage Statement}
\label{sec:llm_usage_statement}
We used Claude (Anthropic) and ChatGPT and Codex (OpenAI) extensively for literature review, coding, running and analyzing experiments, preparing figures, and drafting and editing the text.
They also suggested research designs and experiments, which the authors evaluated and selected.
They proposed object outlines for the physical-robot labels, which an author verified and corrected where needed.
The authors reviewed all AI-assisted content and take full responsibility for the content of this paper.
{
    \small
    \bibliographystyle{ieeenat_fullname}
    \bibliography{main}
}

\clearpage
\maketitlesupplementary
\appendix
\renewcommand{\dbltopfraction}{0.9}\renewcommand{\dblfloatpagefraction}{0.8}\setcounter{dbltopnumber}{4}\renewcommand{\topfraction}{0.9}\renewcommand{\floatpagefraction}{0.8}
\providecommand{\ci}[1]{{\scriptsize #1}}
\ifdefined\fitbox\else\newsavebox{\fitbox}\fi
\providecommand{\fit}[1]{\sbox{\fitbox}{#1}\ifdim\wd\fitbox>\linewidth \resizebox{\linewidth}{!}{\usebox{\fitbox}}\else\usebox{\fitbox}\fi}

\section*{Conventions}
This appendix supports the main paper and is a shortened version of its supplementary material.
Every table caption starts with one of three labels.
SIMULATION marks results on the simulated Unitree H2 and Unitree G1 benchmarks.
REAL DATA OFFLINE (EVIMO) marks results on the recorded handheld event data of the EVIMO dataset (Event-based Independently Moving Objects)~\cite{mitrokhin2019evimo}.
REAL HARDWARE DATA marks measurements on our physical H2 or on our physical event camera.

The method names are those of the main paper (Sec.~\ref{sec:setup-exp}), and PRED-R is the robot-free forecasting variant that is evaluated on EVIMO.

An independently moving object is abbreviated IMO, intersection over union IoU, and the mean IoU over classes mIoU.
R@0.5 is the recall of ground-truth IMO instances at an IoU above 0.5 (Sec.~\ref{sec-eval}).
Forward kinematics is abbreviated FK, an inertial measurement unit IMU, a graphics processing unit GPU and a central processing unit CPU.
Unless a caption says otherwise, a cell with two numbers gives mIoU / R@0.5 in percent, and the horizons are $+0$, $+50$ and $+100$\,ms.
A bracket gives a 95\% bootstrap interval.
An asterisk marks a paired difference whose interval excludes zero, and n.s.\ (not significant) marks one whose interval includes zero.

Unless a caption says otherwise, simulation results use the test sets of the main paper (H2 with 126 sequences in the training layouts and 72 in held-out scenes, G1 with 84 and 42), robot inputs computed from samples at or before the current time $t$ (Sec.~\ref{sec-lookahead}), and three training seeds pooled.
\section{Simulated benchmark}
\label{sec-bench}
This section supports the Datasets paragraph of the main paper (Sec.~\ref{sec:setup-exp}), which states that the noise, hot-pixel, refractory and readout parameters of the event model are fitted to recordings of a real DVXplorer Mini on the H2 head.
It gives the event model, the randomization of the contrast threshold in training and the seven motion categories.
It also defines the six motion regimes of the regime analysis.

\subsection{Robots, motion and camera}
Both robots are simulated in MuJoCo~\cite{todorov2012mujoco}.
On the H2, our own lower-body walking policy drives the 12 leg joints, and it was not retrained for this benchmark.
Waist, arms and head follow scripted references through proportional-derivative joint controllers inside the physics simulation.
Physics runs at 200\,Hz and the policy at 50\,Hz.
The G1 walks with the velocity-tracking policy of the vendor, which controls all 29 joints.
Each sequence lasts 6.5\,s after 2\,s of settling.

Tab.~\ref{tab-categories} lists the seven motion categories.
An arm gesture is either a wave, in which the palm moves from side to side in the image (amplitude 0.08 to 0.18 of the image width at 0.7 to 1.6\,Hz), or a reach with in and out cycles of 1.8 to 3.0\,s.
The palm targets are given in the camera image and solved by damped least-squares inverse kinematics, at a palm depth of 0.40 to 0.60\,m on the H2 and 0.30 to 0.45\,m on the G1.

\begin{table*}[!tp]
\centering
\small
\fit{%
\begin{tabular}{@{}lp{0.62\linewidth}@{}}
\toprule
Category & Command on the H2 \\
\midrule
Standing with sway & zero velocity, waist sway of 4 to 10 (yaw), 1 to 4 (roll) and 2 to 6 (pitch) degrees at 0.15 to 0.5\,Hz, head sway in half of the sequences \\
Straight walking & forward speed from \{0.25, 0.4, 0.55, 0.7, 0.85\}\,m/s, 40\% start from standing, 30\% change speed \\
Turning in place & yaw rate 0.35 to 0.6\,rad/s in either direction, 40\% reverse \\
Walking turns & forward speed 0.25 to 0.6\,m/s with yaw rate 0.25 to 0.5\,rad/s \\
Stop and go & walking for 1.3 to 2.5\,s at 0.3 to 0.7\,m/s alternating with standing for 1.0 to 2.0\,s \\
Gestures while standing & zero velocity with arm gestures \\
Gestures while walking & forward speed 0.25 to 0.55\,m/s with arm gestures \\
\bottomrule
\end{tabular}}
\caption{\textbf{SIMULATION.} The seven motion categories. The G1 uses the same categories with straight walking at 0.2 to 0.8\,m/s.}
\label{tab-categories}
\end{table*}

The event camera has $640\times480$ pixels and a focal length of 666.67 pixels (vertical field of view 39.6 degrees).
On the H2 it sits on the forehead and moves with the head, its optical axis points 25.3 degrees below the horizontal when the robot stands, and it is 1.75\,m above the floor.
The G1 has no neck, so the camera is fixed to the torso at forehead height, 25.4 degrees below the horizontal and 1.28\,m above the floor.
The simulated proprioception is sampled at 200\,Hz and contains the pelvis IMU, a camera IMU, joint positions and velocities, foot contacts, touchdown times, the gait phase, the velocity command, and the camera pose from FK.
The G1 joint vectors are padded with two zero columns so that the network input sizes are the same on both robots, and the position noise of 0.002\,rad is also added to these two columns of the joint positions.

\subsection{Scenes, moving objects and labels}
There are 28 room layouts with a front wall 9 to 12\,m ahead, side walls at 2.6 to 4\,m, and 14 to 23 furniture items (boxes, shelves, tables and floor mats), of which the boxes, shelves and tables are removed when they come within 0.75\,m of the path of the robot.
Three directional lights have random directions and intensities.
Surfaces use 24 procedural scene textures and the IMOs use 12 textures.
Sixteen scene textures and eight IMO textures are used for training and validation, and the remaining eight and four appear only in the held-out test scenes.

The IMOs are kinematic and do not collide.
Each sequence has four object slots, so up to four IMOs are present at once.
The kinds are rolled balls (radius 6 to 15\,cm, 0.5 to 2.5\,m/s), thrown objects on a ballistic path (radius 4 to 9\,cm, 1.5 to 4\,m/s horizontally), pushed boxes and carts (0.3 to 1.2\,m/s), walking person-like figures made of capsules (1.5 to 1.9\,m tall, 0.6 to 1.5\,m/s), and swinging pendulums.
An IMO crosses the view at a point that is drawn along a camera ray at 0.8 to 5\,m, where the pixel of the ray is drawn inside the central half of the image with probability 0.5 and anywhere in the image otherwise.
Labels are rendered at 40\,Hz and $320\times240$ pixels with the classes background, robot body and IMO, and every IMO carries an instance identifier.
The hands of the robot belong to the robot-body class and have their own code, which defines the regime with the hands in view.

\subsection{Event simulator}
\label{sec-eventsim}
Events are generated by our own implementation of a pixel model in the style of v2e~\cite{hu2021v2e}, followed by a model of the DVXplorer readout and data bus.
The pixel model works on the render luminance scaled by the scene illuminance, and the 8-bit render is used as linear radiance without a gamma correction.
It contains an intensity-dependent first-order photoreceptor low-pass filter, per-pixel ON and OFF thresholds with Gaussian mismatch, leak events, shot noise that grows in the dark and hot pixels.
The readout model collects events in frames of 1\,ms with at most one event per pixel per frame, stamps them at the end of the frame, and passes them through a first-in-first-out bus with a throughput cap.
The scene is rendered at 1\,kHz or faster.
The bus cap drops 10.5\% of the events on the H2 and 14.0\% on the G1, and 11.8\% and 15.0\% in the final test sets of the training layouts.

The noise rates, the hot-pixel share, the refractory period, the ratio of the two thresholds and the readout period are fitted to recordings of our own DVXplorer Mini mounted on the head of the physical H2.
The absolute level of the contrast threshold and the cutoff of the photoreceptor could not be identified from these recordings and are datasheet priors.
For this reason the training and validation sequences randomize the sensor, with a contrast threshold between 0.10 and 0.40, a varied threshold spread, leak and shot noise scaled by 0.3 to 3, varied hot pixels, and a scene illuminance of 150 to 800\,lux.
All test sequences use the nominal fitted setting at 400\,lux.
The strap wobble of the camera mount and the limit of the bus were never measured on our hardware, and the noise model of the camera IMU was not fitted to our unit.
Both robots use the same event model and the same wobble model.

\subsection{Splits}
\begin{table*}[!tp]
\centering
\small
\fit{%
\begin{tabular}{@{}lccccc@{}}
\toprule
 & Training & Validation & Test, training layouts & Test, held-out scenes & All \\
\midrule
H2 sequences & 121 & 11 & 42 + 84 = 126 & 36 + 36 = 72 & 330 \\
H2 scored windows & -- & -- & 10,458 & 5,976 & -- \\
G1 sequences & 84 & 14 & 28 + 56 = 84 & 21 + 21 = 42 & 224 \\
G1 scored windows & -- & -- & 6,972 & 3,486 & -- \\
\bottomrule
\end{tabular}}
\caption{\textbf{SIMULATION.} Sequences per split. A sum gives the first-generation test sequences plus the test sequences that were added later with new random seeds and the unchanged generator.}
\label{tab-splits}
\end{table*}

The splits follow the room layouts (Tab.~\ref{tab-splits}).
Twenty layouts are used for training, two for validation and six are held out.
The test sequences in the training layouts use new random seeds.
The held-out test sequences use the six held-out layouts together with the held-out scene and IMO textures.
The test sets of the main paper (Sec.~\ref{sec:setup-exp}) are the union of a first-generation part and a part that was added later.
The added part was generated with the unchanged generator, new seeds and the nominal sensor, and the learned models of Tab.~\ref{tab:h2} of the main paper were trained before it existed.
The settings of Classical were chosen afterwards, on the validation sequences only.
On the G1 every category has the same number of sequences in each of the four test parts.

\subsection{Motion regimes}
\label{sec-regimes}
The regime analysis of the main paper (Tab.~\ref{tab:generalization}) tags every scored window with the definitions of Tab.~\ref{tab-regimes}.
Standing, walking and turning are mutually exclusive and cover all windows.
Foot impacts, arm gestures and hands in view are additional tags that overlap with them and with each other.
The speed and yaw-rate quantities are means over the 0.25\,s before the end of the window.
The foot-impact tag looks 60\,ms past the end of the window.
It only groups windows for the analysis and is not an input of any method.

\begin{table*}[!tp]
\centering
\small
\fit{%
\begin{tabular}{@{}llcccc@{}}
\toprule
 & & \multicolumn{2}{c}{H2 windows} & \multicolumn{2}{c}{G1 windows} \\
\cmidrule(lr){3-4}\cmidrule(l){5-6}
Regime & Definition & Training layouts & Held-out & Training layouts & Held-out \\
\midrule
Standing & mean pelvis speed below 0.08\,m/s and mean absolute yaw rate below 0.15\,rad/s & 2,511 & 1,411 & 2,045 & 939 \\
Turning & mean absolute yaw rate of at least 0.20\,rad/s & 3,861 & 2,407 & 2,406 & 1,113 \\
Walking & neither standing nor turning & 4,086 & 2,158 & 2,521 & 1,434 \\
Foot impacts & a foot touchdown within 60\,ms before or after the end of the window & 2,489 & 1,335 & 2,082 & 1,050 \\
Arm gestures & a scripted arm gesture is active (arm reference more than 0.3\,rad from the default pose) & 2,113 & 1,243 & 1,339 & 618 \\
Hands in view & more than 50 hand pixels in the ground-truth label at the end of the window & 1,962 & 1,098 & 910 & 391 \\
\midrule
All windows & & 10,458 & 5,976 & 6,972 & 3,486 \\
\bottomrule
\end{tabular}}
\caption{\textbf{SIMULATION.} Definitions of the six motion regimes and the number of scored windows in each.}
\label{tab-regimes}
\end{table*}

\section{Evaluation details}
\label{sec-eval}
This section supports the Protocol and metrics paragraph of the main paper (Sec.~\ref{sec:setup-exp}).
It defines how mIoU is pooled, how R@0.5 is computed and why a perfect class mask does not reach 100\%, how the bootstrap intervals are formed, and what these intervals do not cover.

\paragraph{Scored windows and horizons.}
Event windows are 50\,ms long and end every 25\,ms.
Every third window with an index of 6 or higher is scored, which gives the window counts of Tab.~\ref{tab-splits}.
A forecast made at the end $t$ of a window is compared with the label frame at $t+50$\,ms or $t+100$\,ms.
The labels are rendered every 25\,ms, so these horizons are exact in simulation.

\paragraph{mIoU.}
For each method and horizon, the three-class confusion matrix is accumulated over all scored windows of a test set.
With $n_{ij}$ the number of pixels of true class $i$ that are predicted as class $j$,
\begin{equation}
\mathrm{IoU}_c=\frac{n_{cc}}{\sum_j n_{cj}+\sum_i n_{ic}-n_{cc}},\quad
\mathrm{mIoU}=\frac{1}{3}\sum_{c}\mathrm{IoU}_c ,
\end{equation}
over the classes background, robot body and IMO.
The mIoU is therefore pooled over pixels and not averaged over windows or sequences.
The three training seeds of a method are pooled by averaging their counts before the ratios are formed.
On EVIMO the mIoU has two classes and follows the released MAS evaluation (Sec.~\ref{sec-evimo}), so it is not comparable with the three-class mIoU.

\paragraph{R@0.5.}
The ground-truth instances are the IMO instances with at least 20 pixels at $320\times240$.
The predicted instances are the 4-connected components of the predicted IMO class with at least 20 pixels.
Predicted and true instances of a window are matched one to one by the Hungarian algorithm on their IoU, and a true instance counts as found when its matched component has an IoU above 0.5.
R@0.5 is the number of found instances divided by the number of true instances, both summed over all scored windows.
The H2 test set in the training layouts contains 16,448, 16,342 and 16,224 true instances at the three horizons.

\paragraph{Ceiling of R@0.5.}
A method predicts a class map without instance identifiers, so its instances are connected components.
When two true instances touch or overlap in the image, they form one component, which can be matched to only one of them.
The ground-truth class mask scored with this procedure against its own instances therefore does not reach 100\%.
It reaches 88.4\% on the H2 test set in the training layouts and 87.9\% on the H2 held-out scenes, and 83.9\% and 86.1\% on the two G1 test sets.
These values are the R@0.5 of a perfect class mask at the current time, and we use them as the practical ceiling of the metric.

\paragraph{Bootstrap intervals.}
The unit of resampling is the test sequence.
We draw 2000 resamples of the sequences of a test set with replacement, with one fixed random draw that is shared by all tables, recompute the pooled metric on each resample, and report the 2.5th and 97.5th percentiles.
For a difference between two methods, both are evaluated on the same resampled sequences, so the interval is paired.
The seeds are pooled inside each resample.

\paragraph{What the intervals do not cover.}
The intervals measure the sampling error of the test sequences and nothing else.
They do not cover the variation between training runs.

\section{Look-ahead in the simulator inputs and its measured effect}
\label{sec-lookahead}
This section supports the sentences of the Protocol and metrics paragraph that two look-aheads remain, and that a test with a causal wobble on 42 sequences of the H2 test set lowers the R@0.5 of PRED at $+100$\,ms by 0.9 points and its mIoU by 0.6, with the gain over Twin at $+3.1^{*}$ instead of $+4.0^{*}$.
The two look-aheads that the main paper names are the strap wobble of the camera mount at test time and the longer look-ahead of the training inputs (Tab.~\ref{tab-inputs}).

\subsection{Robot inputs as generated and at test time}
The generator of the benchmark computed several robot signals with differences and filters that are centred in time.
Tab.~\ref{tab-inputs} lists them and the causal replacement that the rows of the main paper use at test time.
All weights of the main rows (segmenter, forecast heads and camera-motion predictor) were trained with the inputs as generated.
At test time the same frozen weights read the causal inputs.
Twin, MAS-style and ConvGRU read no robot inputs, so only PRED and Classical are affected.
PRED (zeroed) uses the weights of PRED and reads zeros at test time, so the causal inputs leave its predictions unchanged bit for bit.

\begin{table*}[!tp]
\centering
\small
\fit{%
\begin{tabular}{@{}p{0.2\linewidth}p{0.37\linewidth}p{0.37\linewidth}@{}}
\toprule
Input & As generated (used in training) & At test time (rows of the main paper) \\
\midrule
Gait phase & normalized by the next left touchdown, up to 1.6\,s ahead & from past left touchdowns only, with a standing code when there is no recent stride \\
Foot contacts and touchdowns & central-difference foot speed and a centred median over 5 samples, 15\,ms ahead & the stored contact delayed by 15\,ms, touchdowns are its rising edges \\
Camera gyroscope and accelerometer & forward and central differences with zero-phase filtering over the whole sequence & backward differences of the stored camera pose, a causal second-order Butterworth filter at 40\,Hz, plus the stored noise \\
Joint velocities & central difference, 5\,ms ahead & backward difference of the joint angles without the position noise \\
Velocity command & the next command tick at 50\,Hz, at most one tick period (20\,ms) ahead & the last tick before $t$, at some samples the tick at $t$ itself \\
FK link points & point set chosen with the whole sequence & a point is used only after it passed the visibility test in the current or an earlier window \\
\bottomrule
\end{tabular}}
\caption{\textbf{SIMULATION.} Robot inputs with look-ahead as generated, and their causal form at test time. Signals are sampled at 200\,Hz.}
\label{tab-inputs}
\end{table*}

\subsection{Look-ahead that the causal inputs do not remove}
Two parts of the simulator still use future motion, and the first cannot be removed without generating the data again.
The first is the strap wobble of the camera mount, an assumed second-order low-pass filter (natural frequency 8 to 15\,Hz, damping 0.10 to 0.30) of the torso acceleration.
It is computed from the torso acceleration with a zero-phase filter and central differences, so the camera pose at time $t$ depends on the torso motion after $t$.
This pose produces the events of every method, and its derivatives are the simulated camera IMU that PRED reads.
The second is the threshold that turns the foot height into a contact flag, which is the 2nd percentile of the foot height over the whole sequence.
Of these two parts, the first is the look-ahead at test time that the main paper names, and the second comes in addition to the two look-aheads of the main paper.

Both parts were measured at the input level.
When the future torso path is replaced by a constant-velocity continuation, the gyroscope input of PRED changes by 2.8 to 2.9 degrees per second (root mean square) on H2 sequences with walking or gestures, which is 3 to 4\% of the angular speed of the camera, and by 0.06 degrees per second when the robot stands.
A contact threshold that uses only past samples changes 6 of 231,578 contact flags on the H2 and 30 of 163,926 on the G1, and no touchdown count.

\subsection{Test with a causal wobble}
The events cannot be changed without rendering every sequence again, so we estimated the effect on the input side.
We rebuilt the wobble with a causal filter, replaced the contact threshold by a running one, recomputed the robot inputs, and evaluated the frozen weights.
This study was run on the first-generation test sequences only (42 and 36 sequences on the H2, 28 and 21 on the G1), so its numbers must not be compared with the tables on the full test sets.
The test with a causal wobble in the Protocol and metrics paragraph of the main paper is this study, which also replaces the contact threshold.
On the 42 first-generation H2 test sequences of the training layouts, PRED loses 0.9 points of R@0.5 and 0.6 points of mIoU at $+100$\,ms, and its R@0.5 gain over Twin goes from $+4.0^{*}$ to $+3.1^{*}$.
The main paper calls this estimate conservative (Sec.~\ref{sec:setup-exp}). It has a known weakness, so we treat it as neither an upper nor a lower bound of the effect of the look-ahead.
The causal wobble is the stored wobble delayed by 10\,ms.
The rebuilt camera IMU therefore disagrees with the events, which still contain the original wobble, by 38.6 degrees per second (root mean square) on the scored H2 windows in the training layouts, 55\% of the angular speed of the camera, and by 27.8 degrees per second on the G1.
The variant removes the look-ahead and adds this mismatch at the same time, and the effect of the look-ahead alone was not measured.
The events of all rows of all tables still contain the wobble that was computed with look-ahead, so we do not claim that the test inputs are free of look-ahead.
A regeneration of the test sets, with new events from a causal mount model, was not run.

\section{Additional simulation results}
\label{sec-more}
This section supports the statements of the main paper in the comparison with the baselines (Sec.~\ref{sec:proprio}) and in the analysis of the sources of the gains (Sec.~\ref{sec:limit}).

\subsection{Forecast against a copy of the own current mask}
\label{sec-copy}
The Forecasting paragraph states that the forecast of PRED is $8.3^{*}$ points of R@0.5 above a copy of its own current mask at $+100$\,ms on the H2, whereas the forecast of MAS-style is no better than its copy.
Tab.~\ref{tab-copy} gives this comparison for every learned method.

\begin{table*}[!tp]
\centering
\small
\fit{%
\begin{tabular}{@{}llcccccc@{}}
\toprule
 & & \multicolumn{3}{c}{$+50$\,ms} & \multicolumn{3}{c}{$+100$\,ms} \\
\cmidrule(lr){3-5}\cmidrule(l){6-8}
Robot & Method & Forecast & Copy & Difference & Forecast & Copy & Difference \\
\midrule
H2 & PRED & 38.2 & 28.8 & $+9.4^{*}$ \ci{$[+8.3,+10.6]$} & 24.5 & 16.2 & $+8.3^{*}$ \ci{$[+6.7,+9.9]$} \\
 & Twin & 32.8 & 26.6 & $+6.3^{*}$ \ci{$[+5.3,+7.3]$} & 21.0 & 14.6 & $+6.4^{*}$ \ci{$[+5.3,+7.6]$} \\
 & MAS-style & 31.3 & 31.3 & $-0.0$ \ci{$[-0.0,+0.0]$} & 19.3 & 19.3 & $-0.0$ \ci{$[-0.0,+0.0]$} \\
 & ConvGRU & 22.6 & 18.8 & $+3.7^{*}$ \ci{$[+3.1,+4.5]$} & 14.0 & 9.9 & $+4.1^{*}$ \ci{$[+3.2,+5.0]$} \\
\midrule
G1 & PRED & 45.7 & 35.9 & $+9.8^{*}$ \ci{$[+8.3,+11.4]$} & 30.0 & 22.2 & $+7.8^{*}$ \ci{$[+6.7,+9.1]$} \\
 & Twin & 38.3 & 32.8 & $+5.6^{*}$ \ci{$[+4.5,+6.8]$} & 24.5 & 20.0 & $+4.5^{*}$ \ci{$[+3.6,+5.6]$} \\
 & MAS-style & 37.1 & 37.1 & $-0.0$ \ci{$[-0.0,+0.0]$} & 24.2 & 24.2 & $-0.0^{*}$ \ci{$[-0.1,-0.0]$} \\
 & ConvGRU & 27.1 & 22.3 & $+4.8^{*}$ \ci{$[+3.6,+6.2]$} & 17.2 & 13.8 & $+3.4^{*}$ \ci{$[+2.4,+4.3]$} \\
\bottomrule
\end{tabular}}
\caption{\textbf{SIMULATION.} R@0.5 of the forecast of each method and of a copy of its own current mask, scored at the same future time, on the test sets in the training layouts.}
\label{tab-copy}
\end{table*}

In mIoU the forecast of PRED is above its copy by $+5.8^{*}$ and $+5.5^{*}$ points at $+50$ and $+100$\,ms on the H2 and by $+5.8^{*}$ and $+5.4^{*}$ on the G1, and that of Twin by $+3.0^{*}$ and $+3.6^{*}$ on the H2 and $+2.6^{*}$ and $+3.0^{*}$ on the G1.
The forecast of MAS-style equals its copy to one decimal in every cell, because its forecast is its current mask.
On the H2 held-out scenes the forecast of PRED is $+7.9^{*}$ points of R@0.5 above its copy at $+100$\,ms.

The Ground-truth copy is the current ground truth scored at the future time, and it is the best that any method could reach without moving its mask.
In mIoU, PRED is above the Ground-truth copy at $+100$\,ms on the H2 by $+2.4^{*}$ $[+1.5,+3.2]$ in the training layouts, the value quoted in the main paper (Sec.~\ref{sec:proprio}).

\subsection{Forecast terms}
\label{sec-terms}
The Forecast terms paragraph changes one term of the forecast at test time on the H2 training layouts.
Tab.~\ref{tab-terms} repeats this on the held-out scenes and gives the paired differences with their intervals.
The G1 has no such runs.

\begin{table*}[!tp]
\centering
\small
\fit{%
\begin{tabular}{@{}lcccc@{}}
\toprule
 & \multicolumn{2}{c}{Training layouts} & \multicolumn{2}{c}{Held-out scenes} \\
\cmidrule(lr){2-3}\cmidrule(l){4-5}
Variant at test time & $+50$\,ms & $+100$\,ms & $+50$\,ms & $+100$\,ms \\
\midrule
PRED & 69.8 / 38.2 & 59.2 / 24.5 & 69.6 / 39.9 & 58.7 / 25.0 \\
Constant-velocity camera motion & 68.2 / 33.3 & 57.3 / 19.4 & 67.9 / 34.2 & 56.5 / 19.0 \\
Zero camera motion & 69.2 / 34.6 & 58.6 / 21.9 & 69.0 / 35.5 & 58.4 / 22.9 \\
No robot displacement & 66.1 / 34.6 & 56.4 / 21.9 & 65.9 / 35.4 & 56.2 / 22.9 \\
\textit{Oracle, true future camera motion} & \textit{71.0 / 41.5} & \textit{62.4 / 27.2} & \textit{70.5 / 43.6} & \textit{61.8 / 28.2} \\
\midrule
\multicolumn{5}{@{}l}{\textit{Paired differences in R@0.5}}\\
PRED minus constant velocity & $+4.9^{*}$ \ci{$[+4.2,+5.6]$} & $+5.1^{*}$ \ci{$[+4.2,+5.9]$} & $+5.7^{*}$ \ci{$[+4.6,+6.8]$} & $+5.9^{*}$ \ci{$[+4.5,+7.4]$} \\
PRED minus zero camera motion & $+3.6^{*}$ \ci{$[+2.9,+4.2]$} & $+2.7^{*}$ \ci{$[+1.6,+3.7]$} & $+4.4^{*}$ \ci{$[+3.2,+5.6]$} & $+2.1^{*}$ \ci{$[+0.4,+3.7]$} \\
PRED minus no robot displacement & $+3.6^{*}$ & $+2.6^{*}$ \ci{$[+1.6,+3.7]$} & $+4.5^{*}$ & $+2.0^{*}$ \ci{$[+0.3,+3.7]$} \\
Oracle minus PRED & $+3.3^{*}$ \ci{$[+2.7,+3.8]$} & $+2.7^{*}$ \ci{$[+2.1,+3.2]$} & $+3.7^{*}$ \ci{$[+2.8,+4.6]$} & $+3.3^{*}$ \ci{$[+2.5,+4.1]$} \\
\midrule
\multicolumn{5}{@{}l}{\textit{Paired differences in mIoU}}\\
PRED minus constant velocity & $+1.6^{*}$ \ci{$[+1.3,+1.8]$} & $+2.0^{*}$ \ci{$[+1.7,+2.3]$} & $+1.7^{*}$ \ci{$[+1.4,+2.0]$} & $+2.2^{*}$ \ci{$[+1.7,+2.7]$} \\
PRED minus zero camera motion & $+0.7^{*}$ & $+0.6^{*}$ \ci{$[+0.3,+1.0]$} & $+0.6^{*}$ & $+0.3$ \\
PRED minus no robot displacement & $+3.7^{*}$ \ci{$[+3.4,+3.9]$} & $+2.9^{*}$ \ci{$[+2.5,+3.3]$} & $+3.7^{*}$ & $+2.5^{*}$ \\
Oracle minus PRED & $+1.2^{*}$ \ci{$[+1.0,+1.3]$} & $+3.2^{*}$ \ci{$[+2.9,+3.5]$} & $+1.0^{*}$ \ci{$[+0.7,+1.2]$} & $+3.1^{*}$ \ci{$[+2.6,+3.5]$} \\
\bottomrule
\end{tabular}}
\caption{\textbf{SIMULATION}, H2. One term of the forecast is changed at test time with the same weights. Three-class mIoU / R@0.5 in the upper block. The oracle uses privileged future camera motion and joint state and is not a method.}
\label{tab-terms}
\end{table*}

The held-out scenes repeat the pattern of the training layouts.
Constant-velocity extrapolation of the camera motion is worse than assuming no camera motion.
With the true future camera motion and joint state, mIoU at $+100$\,ms rises by $3.2^{*}$ points and R@0.5 by $2.7^{*}$ points on the training layouts.
The row label, here and in Tab.~\ref{tab:limit}(a) of the main paper, and the corresponding sentence of the main paper name the camera motion only.
The oracle also uses the true future joint state, so this gain belongs to both inputs together and cannot be assigned to the camera-motion predictor alone.

\subsection{Per-seed results and component ablations}
\label{sec-seeds}
The Components paragraph states that removing the geometric channels or the FiLM robot state (feature-wise linear modulation~\cite{perez2018film}) has no effect that we can separate from the variation between training seeds.
This subsection gives the results per seed and the ablations.

\begin{table}[!tbp]
\centering
\small
\fit{%
\begin{tabular}{@{}lllccccc@{}}
\toprule
Robot & Method & Horizon & Seed 0 & Seed 1 & Seed 2 & Range & Pooled \\
\midrule
H2 & PRED & $+0$\,ms & 62.8 & 63.7 & 60.7 & 2.97 & 62.4 \\
 &  & $+50$\,ms & 38.2 & 39.1 & 37.3 & 1.85 & 38.2 \\
 &  & $+100$\,ms & 24.3 & 25.3 & 23.9 & 1.32 & 24.5 \\
 & Twin & $+0$\,ms & 56.8 & 60.3 & 54.1 & 6.25 & 57.1 \\
 &  & $+50$\,ms & 33.0 & 34.5 & 31.0 & 3.53 & 32.8 \\
 &  & $+100$\,ms & 21.3 & 22.0 & 19.6 & 2.36 & 21.0 \\
 & MAS-style & $+0$\,ms & 47.6 & 39.0 & 47.4 & 8.57 & 44.7 \\
 &  & $+50$\,ms & 32.9 & 28.3 & 32.6 & 4.52 & 31.3 \\
 &  & $+100$\,ms & 20.3 & 17.5 & 20.0 & 2.77 & 19.3 \\
 & ConvGRU & $+0$\,ms & 44.2 & 42.5 & 44.1 & 1.76 & 43.6 \\
 &  & $+50$\,ms & 22.5 & 22.0 & 23.1 & 1.13 & 22.6 \\
 &  & $+100$\,ms & 14.3 & 13.3 & 14.4 & 1.10 & 14.0 \\
 & PRED (zeroed) & $+0$\,ms & 56.9 & 57.3 & 54.7 & 2.64 & 56.3 \\
 &  & $+50$\,ms & 31.9 & 32.4 & 31.0 & 1.45 & 31.8 \\
 &  & $+100$\,ms & 20.1 & 20.4 & 19.4 & 0.96 & 20.0 \\
\midrule
G1 & PRED & $+0$\,ms & 67.7 & 64.6 & 64.7 & 3.04 & 65.7 \\
 &  & $+50$\,ms & 46.7 & 45.5 & 44.8 & 1.95 & 45.7 \\
 &  & $+100$\,ms & 30.2 & 30.3 & 29.6 & 0.70 & 30.0 \\
 & Twin & $+0$\,ms & 59.0 & 64.0 & 58.8 & 5.26 & 60.6 \\
 &  & $+50$\,ms & 37.2 & 40.5 & 37.3 & 3.35 & 38.3 \\
 &  & $+100$\,ms & 23.6 & 26.1 & 23.7 & 2.56 & 24.5 \\
 & MAS-style & $+0$\,ms & 47.0 & 43.0 & 51.5 & 8.47 & 47.1 \\
 &  & $+50$\,ms & 37.5 & 34.7 & 39.1 & 4.34 & 37.1 \\
 &  & $+100$\,ms & 24.3 & 23.0 & 25.3 & 2.31 & 24.2 \\
 & ConvGRU & $+0$\,ms & 41.9 & 42.3 & 45.0 & 3.05 & 43.1 \\
 &  & $+50$\,ms & 25.7 & 26.7 & 29.1 & 3.40 & 27.1 \\
 &  & $+100$\,ms & 15.8 & 17.1 & 18.6 & 2.89 & 17.2 \\
 & PRED (zeroed) & $+0$\,ms & 61.4 & 58.5 & 58.2 & 3.16 & 59.4 \\
 &  & $+50$\,ms & 38.6 & 37.4 & 37.2 & 1.42 & 37.8 \\
 &  & $+100$\,ms & 24.6 & 24.3 & 23.9 & 0.77 & 24.3 \\
\bottomrule
\end{tabular}}
\caption{\textbf{SIMULATION.} R@0.5 per training seed on the test sets in the training layouts. Range is the largest minus the smallest seed value, and Pooled is the value of the main tables. For ConvGRU on the G1, which the main paper does not list, Pooled is computed in the same way.}
\label{tab-perseed}
\end{table}

Tab.~\ref{tab-perseed} shows that the three seeds of PRED span 3.0 points of R@0.5 at $+0$\,ms on the H2 and 1.3 points at $+100$\,ms.
At $+100$\,ms over all windows, PRED is above Twin, MAS-style and PRED (zeroed) in every seed, on both robots and on both test sets.

\begin{table*}[!tp]
\centering
\small
\fit{%
\begin{tabular}{@{}lcccccc@{}}
\toprule
 & \multicolumn{3}{c}{Training layouts} & \multicolumn{3}{c}{Held-out scenes} \\
\cmidrule(lr){2-4}\cmidrule(l){5-7}
Model, three seeds pooled & $+0$\,ms & $+50$\,ms & $+100$\,ms & $+0$\,ms & $+50$\,ms & $+100$\,ms \\
\midrule
PRED & 81.79 / 62.39 & 69.81 / 38.21 & 59.24 / 24.50 & 81.63 / 63.49 & 69.59 / 39.88 & 58.74 / 24.95 \\
Without compensated events & 78.47 / 57.22 & 67.91 / 34.58 & 57.80 / 21.60 & 78.82 / 59.93 & 68.05 / 37.51 & 57.61 / 22.96 \\
Without geometric channels & 81.96 / 61.75 & 69.11 / 37.65 & 58.51 / 23.55 & 82.26 / 62.92 & 69.13 / 39.24 & 58.12 / 24.03 \\
Without FiLM robot state & 81.88 / 64.09 & 70.01 / 39.01 & 59.42 / 24.86 & 81.59 / 64.60 & 69.61 / 40.61 & 58.82 / 24.97 \\
Twin & 78.64 / 57.08 & 64.93 / 32.82 & 55.83 / 20.98 & 79.35 / 59.66 & 65.30 / 34.05 & 56.11 / 21.78 \\
\bottomrule
\end{tabular}}
\caption{\textbf{SIMULATION}, H2. Component ablations with two decimals. Three-class mIoU / R@0.5. A component is removed by setting its input to zero in training and at test time, and each model is retrained with three seeds.}
\label{tab-ablation}
\end{table*}

\begin{table*}[!tp]
\centering
\small
\fit{%
\begin{tabular}{@{}lcccc@{}}
\toprule
 & \multicolumn{2}{c}{$+0$\,ms} & \multicolumn{2}{c}{$+100$\,ms} \\
\cmidrule(lr){2-3}\cmidrule(l){4-5}
Ablation minus PRED & Pooled & Seeds 0, 1, 2 & Pooled & Seeds 0, 1, 2 \\
\midrule
Without compensated events & $-5.17^{*}$ \ci{$[-6.38,-4.00]$} & $-6.06$, $-5.87$, $-3.58$ & $-2.91^{*}$ \ci{$[-3.88,-2.00]$} & $-2.28$, $-4.05$, $-2.39$ \\
Without geometric channels & $-0.64^{*}$ \ci{$[-1.01,-0.26]$} & $-1.44$, $-0.91$, $+0.42$ & $-0.95^{*}$ \ci{$[-1.30,-0.64]$} & $-0.41$, $-1.79$, $-0.65$ \\
Without FiLM robot state & $+1.70^{*}$ \ci{$[+1.29,+2.12]$} & $-0.17$, $+2.69$, $+2.57$ & $+0.36^{*}$ \ci{$[+0.04,+0.66]$} & $+0.81$, $+0.09$, $+0.17$ \\
\midrule
PRED, seed 1 minus seed 2 & \multicolumn{2}{c}{$+2.97^{*}$ \ci{$[+2.23,+3.70]$}} & \multicolumn{2}{c}{$+1.32^{*}$ \ci{$[+0.75,+1.91]$}} \\
\bottomrule
\end{tabular}}
\caption{\textbf{SIMULATION}, H2 training layouts. Paired differences in R@0.5 of each ablation to PRED, pooled over seeds and per seed index. The last row applies the same bootstrap to two seeds of the unchanged PRED.}
\label{tab-ablationseed}
\end{table*}

Tab.~\ref{tab-ablation} gives the ablations and Tab.~\ref{tab-ablationseed} their differences to PRED per seed.
The last row of Tab.~\ref{tab-ablationseed} shows the difficulty.
Two seeds of the same unchanged model differ by $2.97^{*}$ points at $+0$\,ms and $1.32^{*}$ points at $+100$\,ms under the same bootstrap, because the bootstrap samples test sequences and not training runs.
The pooled differences of the models without the geometric channels ($-0.64^{*}$ and $-0.95^{*}$) and without the FiLM robot state ($+1.70^{*}$ and $+0.36^{*}$) are of this size or smaller, and at $+0$\,ms their per-seed values do not agree in sign.
Only the removal of the motion-compensated events has an effect that holds at the level of seeds.
Without them the model is not different from Twin at the current time ($+0.14$ $[-0.34,+0.59]$ points of R@0.5).
We therefore make no claim about a separate benefit of the geometric channels or of the FiLM robot state, and we do not claim that removing the FiLM robot state improves the result.

\section{EVIMO}
\label{sec-evimo}
This section supports the EVIMO part of the main paper (Sec.~\ref{sec:evimo}).
It gives the evaluation protocol, the R@0.5 value that we could not reproduce, the training and camera-rotation input of PRED-R, and the row with a noisy future pose.
All numbers of this section are REAL DATA OFFLINE on the 21 official test sequences of EVIMO, recorded with a handheld camera.

\subsection{Protocol and metrics}
\label{sec-evimoprotocol}
We use the frames of the released MAS validation loop.
Every method starts from the same frozen mask, the output of the released MAS checkpoint for the current sample.
The target $t_1$ is the next annotated sample, which is the target of the released validation loop.
The targets at $+50$ and $+100$\,ms are the annotated samples nearest to $t+50$\,ms and $t+100$\,ms, and a pair is scored only when that sample lies within 15\,ms of the nominal horizon.

The mIoU is the mean of the object IoU and the background IoU as defined in the released MAS code, averaged over the frames of a sequence, then over the sequences of a class, then over the six classes.
R@0.5 follows the definition in the appendix of the MAS paper as we implement it.
Predicted instances are the 8-connected components of the mask with at least 20 pixels, true instances are the EVIMO object identifiers, the two sets are matched one to one by the Hungarian algorithm on IoU, an instance counts as found at an IoU above 0.5, and instances are pooled per sequence.
Intervals come from 2000 paired bootstrap resamples of the 21 sequences, stratified by class, with the mean over the three seeds of PRED-R taken inside each resample.

\subsection{R@0.5 that we could not reproduce}
\label{sec-evimorecall}
All rows of the EVIMO table of the main paper (Tab.~\ref{tab:evimo}) are our evaluations with one metric implementation, and this implementation does not reproduce the R@0.5 that the MAS paper reports.
With the released protocol our implementation of the published definition gives 66.43, against our six-class mean of 84.78 from Tab.~I of the MAS paper, while the mIoU of the same run agrees with the reported values (78.78 against a six-class mean of 78.05).
We tried 596 variants of the metric.
The families were the pooling over frames, sequences or classes, the handling of frames with an empty mask, a strict or non-strict IoU threshold, mask thresholds from 0.3 to 0.7, a success criterion on the point-based IoU, Hungarian matching with 8-connected or 4-connected components, minimum component sizes of 0, 20, 50 and 100 pixels, the whole mask as one instance, true instances as identifiers or as connected components, instances pooled or a ratio per frame, a restriction to pixels with events, and the outputs at $+0$\,ms, at the next annotation, at $+100$\,ms and in the 10\,Hz emulation.
The highest value of any variant is 79.40 (share of frames with a point-based IoU of at least 0.5 at $+0$\,ms), and the best variant with Hungarian matching reaches 73.28.
We do not know the reason for the difference.
The comparison of the main paper does not depend on it, because every row of our table is scored by the same implementation.

\subsection{PRED-R and its camera-rotation input}
\label{sec-predr}
PRED-R keeps the released MAS checkpoint frozen, so its mask at $+0$\,ms is the MAS mask.
The residual network is a small U-Net with about one million parameters that works at half resolution.
Its 13 input channels are the MAS probability at $t$ and at the three previous annotated samples, an event-count image and a mean-timestamp image of the current 50\,ms window, the current probability warped by the camera rotation, the rotational flow of the past and of the predicted camera rotation, and constants for the horizon and the past gap.
It uses no depth and no object pose.
It is trained on the official training split (34 sequences, 63,109 annotated frames) for 6000 iterations with a batch size of 32, AdamW~\cite{loshchilov2019decoupledweightdecayregularization} with a learning rate of $3\cdot10^{-4}$ and cosine decay, a Huber loss, horizons drawn uniformly between 20 and 110\,ms, and three seeds, and the final checkpoint is used.

The camera-rotation input of PRED-R is synthesized from the motion-capture poses of EVIMO and not taken from a sensor on the camera.
For the causal rows, the poses up to the current time are passed through an IMU model with a gyroscope bias drawn per axis and sequence with a standard deviation of 0.01\,rad/s, white noise with a standard deviation of 0.02\,rad/s per axis and 50\,ms window and a latency of 10\,ms, and the resulting angular velocity is extrapolated at a constant rate over the horizon.
This signal stands in for a gyroscope.

\subsection{Rows with a noisy future pose}
\label{sec-noisypose}
The row with a noisy future pose in Tab.~\ref{tab:evimo} of the main paper uses the recorded future camera pose, which a handheld camera does not have.
It stands in for the motion that a robot plans, and it is not causal.
The rotation over the horizon is the true rotation over the interval shifted back by 20\,ms, scaled by $1+e$ with $e$ drawn per sequence with a standard deviation of 0.10, plus a bias with a standard deviation of 0.01\,rad/s per axis and sequence and white noise with a standard deviation of 0.02\,rad/s per axis and window.
This corresponds to a scale error of 10\% and a latency of 20\,ms.

\section{Implementation details}
\label{sec-impl}
This section supports the Implementation paragraph of the main paper (Sec.~\ref{sec:setup-exp}) and the three details that the method section (Sec.~\ref{sec:method}) moves to the supplement, namely the floor-validity mask with its thresholds, the temporal residual map, and the propagation of the floor plane into the predicted camera frame.
The notation is that of the method section.

\subsection{Input representation}
The simulated sensor has $640\times480$ pixels.
Events are binned $2\times2$ to $H\times W=240\times320$, at which the focal length is 333.3 pixels, and all networks, labels and metrics use this resolution.
An event window lasts $\Delta t=50$\,ms and a new window ends every $\delta t=25$\,ms.
The voxel grid $\mathbf{V}_t$ has $B=2$ bins of 25\,ms with ON minus OFF counts, standardized over its non-zero cells.
The benchmark stores the events of a window as counts in $M=2B=4$ subintervals of 12.5\,ms per polarity, and the cache from which PRED, Twin, MAS-style, ConvGRU and Classical read these counts caps them at 15 per pixel, subinterval and polarity.
The benchmark stores raw events only for a few sequences.
The motion compensation therefore warps each subinterval from its centre time to the end of the window, as in the method section.
The proprioceptive evidence $\mathbf{A}_t$ has $B+9=11$ channels, the ego-motion flow (2), the floor-validity mask (1), the compensated voxel grid (2), the event-count map (1), the mean-time map (1), the temporal residual map (1), the robot-body mask (1) and the self-motion flow (2).

\subsection{Floor-validity mask}
With the viewing ray $\mathbf{r}=\mathbf{K}^{-1}(x,y,1)^\top$ of a pixel $\mathbf{x}=(x,y)^\top$ and the floor plane $\mathbf{n}_t^\top\mathbf{X}=-h_t^{\mathrm{cam}}$ in the camera frame, the depth of the intersection of the ray with the floor is
\begin{equation}
\lambda_t(\mathbf{x})=-\frac{h_t^{\mathrm{cam}}}{\mathbf{n}_t^\top\mathbf{r}} .
\end{equation}
The validity mask is
\begin{equation}
F_t(\mathbf{x})=
\begin{cases}
1 & \text{if } \mathbf{n}_t^\top\mathbf{r}<-\epsilon \text{ and } 0<\lambda_t(\mathbf{x})<\lambda_{\max},\\
0 & \text{otherwise,}
\end{cases}
\end{equation}
with $\epsilon=0.02$ and $\lambda_{\max}=12$\,m.
Pixels with $F_t(\mathbf{x})=1$ use the plane-induced warp of the method section, and all other pixels use the rotation alone.

The minus sign of that warp follows from the sign of the depth.
A floor point is $\mathbf{X}_t=\lambda_t(\mathbf{x})\,\mathbf{r}$ with $\lambda_t(\mathbf{x})>0$, so with $\mathbf{X}_s\approx\hat{\mathbf{R}}_{t\to s}\mathbf{X}_t+\hat{\mathbf{d}}_{t\to s}$
\begin{equation}
\frac{1}{\lambda_t(\mathbf{x})}\mathbf{X}_s\approx\hat{\mathbf{R}}_{t\to s}\mathbf{r}+\frac{1}{\lambda_t(\mathbf{x})}\hat{\mathbf{d}}_{t\to s}
=\hat{\mathbf{R}}_{t\to s}\mathbf{r}-\frac{\mathbf{n}_t^\top\mathbf{r}}{h_t^{\mathrm{cam}}}\hat{\mathbf{d}}_{t\to s} ,
\end{equation}
and the division by the positive depth does not change the projection.

\subsection{Count, mean-time and temporal residual maps}
Let $n(\mathbf{x})$ be the number of compensated events at a pixel, summed over the four subintervals and both polarities.
The event-count map is $N_t(\mathbf{x})=\min\big(1,\log(1+n(\mathbf{x}))/\log 17\big)$.
The mean-time map $T_t(\mathbf{x})$ is the count-weighted mean of the normalized centre times of the subintervals, which are 0.125, 0.375, 0.625 and 0.875, and it is zero where there are no events.
The temporal residual map is
\begin{equation}
Z_t(\mathbf{x})=\frac{|E_t(\mathbf{x})-L_t(\mathbf{x})|}{\sqrt{E_t(\mathbf{x})+L_t(\mathbf{x})+1}} ,
\end{equation}
where $E_t$ and $L_t$ are the compensated event counts of the first and the second half of the window, summed over both polarities and smoothed with a $3\times3$ box filter.
Static structure that is warped correctly falls on the same pixels in both halves, and an independently moving object does not.
In the implementation the channel that enters the network is $\min(1,Z_t/3)$.
The main paper describes this map in words only (Sec.~\ref{sec:proprioceptive_evidence}).

\subsection{Floor plane in the predicted camera frame}
The predicted camera motion $\hat{\boldsymbol{\xi}}_h$ gives the rotation $\hat{\mathbf{R}}_{t+h\to t}$ and the translation $\hat{\mathbf{d}}_{t+h\to t}$ that map points from the predicted future camera frame to the current frame.
The floor plane is carried into the predicted frame by
\begin{equation}
\hat{\mathbf{n}}_{t+h}=\hat{\mathbf{R}}_{t+h\to t}^{\top}\mathbf{n}_t,\qquad
\hat{h}_{t+h}^{\mathrm{cam}}=h_t^{\mathrm{cam}}+\mathbf{n}_t^\top\hat{\mathbf{d}}_{t+h\to t} .
\end{equation}
The warp of the method section is then applied with $\hat{\mathbf{R}}_{t+h\to t}$, $\hat{\mathbf{d}}_{t+h\to t}$, $\hat{\mathbf{n}}_{t+h}$ and $\hat{h}_{t+h}^{\mathrm{cam}}$, including the validity mask above for the predicted plane, and gives the sampling offset $\mathbf{D}_h^{\mathrm{ego}}(\mathbf{x})=\mathcal{W}_{t+h\to t}(\mathbf{x})-\mathbf{x}$.
The self-motion offset $\mathbf{D}_h^{\mathrm{self}}$ is computed on a grid of every fourth pixel from the nearest projected link point and is constant inside each block of $4\times4$ pixels.
The body gate $\alpha_h$ is set to zero where the nearest predicted link projection is 40 pixels or farther away.

\subsection{Networks}
The segmenter is the released MAS network, a recurrent U-Net with four encoder stages of stride 2 that end in convolutional gated recurrent units (64 to 512 channels), two residual blocks at $1/16$ resolution and a decoder with summed skip connections.
It starts from the released checkpoint.
The proprioceptive evidence enters through a $3\times3$ convolution of stride 2 that is initialized to zero and added to the first encoder stage, and the robot-state vector $\boldsymbol{\eta}_t$ modulates the 512-channel bottleneck by FiLM, also initialized to the identity.
The nine entries of $\boldsymbol{\eta}_t$ are the sine and cosine of the gait phase, a support indicator, the two foot contacts, the three components of the camera angular velocity and the norm of the specific force of the camera IMU.
The support indicator is one when no gait phase is defined, for example while the robot stands (the standing code of Tab.~\ref{tab-inputs}), in which case the sine and cosine are set to zero, and it is zero otherwise.
The forecast head is an attention layer with eight heads that is queried by a sinusoidal code of the horizon, followed by a flow decoder with skip connections from the encoder.
Its output passes a hyperbolic tangent and is scaled by $v_{\max}h$ with $v_{\max}=100$ pixels per second, which bounds the residual to 5 and 10 pixels per coordinate at $+50$ and $+100$\,ms.

The camera-motion predictor reads the last 200\,ms of the robot signals at 100\,Hz, 21 steps with 82 features (camera IMU, joint positions and velocities, foot contacts, gait phase, velocity command, odometry velocity, camera height and time since the last touchdown).
A gated recurrent unit with 128 units and a multilayer perceptron output the residual $\boldsymbol{\mu}_h$ and its log-variance for both horizons, and the residual scale is $\rho=1/20$.
The predictor has 207,384 parameters.
At inference PRED uses 34.36 million parameters, of which the segmenter has 31.37 million, the forecast head 2.62 million, the camera-motion predictor 0.21 million, the FiLM layers 0.15 million and the convolution of the proprioceptive evidence 0.006 million.
Twin uses 34.15 million parameters, MAS-style 34.43 million, ConvGRU 0.40 million and the released MAS network 33.99 million.

\subsection{Training}
\begin{table*}[!tp]
\centering
\small
\fit{%
\begin{tabular}{@{}p{0.3\linewidth}p{0.64\linewidth}@{}}
\toprule
Item & Setting \\
\midrule
\multicolumn{2}{@{}l}{\textit{Stage 1, segmenter and forecast heads}}\\
Iterations and optimizer & 10,000 iterations of AdamW with a weight decay of $10^{-4}$ \\
Batch & 4 clips of 6 consecutive windows, the first 2 windows only warm up the recurrent state \\
Training clips & 10,043 clips from the 121 H2 training sequences, clip starts every 3 windows \\
Peak learning rates & $10^{-4}$ for the pretrained weights and the IMO head, $5\cdot10^{-4}$ for the convolution of the proprioceptive evidence and the FiLM layers, $2\cdot10^{-4}$ for the forecast heads \\
Schedule & linear warm-up over 200 steps, then cosine decay to 2\% of the peak \\
Gradient clipping & norm 1.0 for the segmenter and 5.0 for the heads \\
Augmentation & horizontal flip and polarity inversion, each with probability 0.5 \\
Modality dropout & $p_{\mathrm{drop}}=0.3$ per clip \\
Forecast loss in stage 1 & cross-entropy and Dice with class weights 1, 2 and 5 \\
\midrule
\multicolumn{2}{@{}l}{\textit{Stage 2, forecast head alone}}\\
Iterations & 5,000 iterations, learning rate $2\cdot10^{-4}$, gradient clipping at norm 5, segmenter frozen \\
Loss & unweighted cross-entropy and Dice, $\mathcal{L}_{\mathrm{fc}}$ of the method section \\
\midrule
\multicolumn{2}{@{}l}{\textit{Camera-motion predictor}}\\
Optimizer & AdamW, learning rate $10^{-3}$, weight decay $10^{-4}$, cosine schedule over 60 epochs, batches of 512 windows, gradient clipping at norm 1.0 \\
Selection & epoch with the lowest validation loss, one seed \\
Use in training & predictions for the training sequences come from two networks that were each trained on half of the training sequences, so no sequence is predicted by a network that saw it \\
\midrule
\multicolumn{2}{@{}l}{\textit{Common}}\\
Seeds and checkpoint & seeds 0, 1 and 2, last iterate without checkpoint selection \\
Robot inputs in training & as generated, with the look-ahead of Sec.~\ref{sec-lookahead} \\
\bottomrule
\end{tabular}}
\caption{\textbf{SIMULATION.} Training settings of PRED on the H2. The G1 models are trained separately on the G1 training sequences with the same settings.}
\label{tab-hyper}
\end{table*}

Tab.~\ref{tab-hyper} lists the training settings.
PRED is trained in two stages.
The first stage trains the segmenter and the forecast heads together, and the second stage fine-tunes the forecast head alone with the unweighted loss while everything else is frozen.
Two choices, the dense forecast head in place of a head with one affine motion per object and the unweighted forecast loss, were made on the validation split with seed 0 before the corresponding test predictions.
Twin and the second stage with the unweighted loss were added after test results of earlier models on the first-generation H2 test sequences had been read.
The camera-motion predictor is trained once and shared by the three seeds.
At test time the frozen weights process each sequence window by window with the recurrent state carried over.
On the shared server the first stage of one seed took 3.4 hours and the second stage about one hour.

Twin uses the same architecture, data, two-stage recipe and seeds as PRED with all robot inputs set to zero, and therefore without modality dropout and without the computed robot displacement.
MAS-style is the MAS network with our three-class output, trained on events alone from the released checkpoint for 7,000 iterations with batches of 4 clips of 5 windows and a learning rate of $10^{-4}$.
ConvGRU is trained from scratch for 7,000 iterations with batches of 6 clips of 6 windows and a learning rate of $10^{-3}$, and it outputs the three classes at the three horizons directly, without a warp.
Classical thresholds the residual of the motion-compensated events, takes the robot-body mask from FK, warps both by the computed robot displacement and moves each object at constant velocity.

\section{Physical H2}
\label{sec-real}
This section supports the part of the main paper on the physical H2 (Sec.~\ref{sec:real}).
Unless stated otherwise, the tables and numbers of this section are REAL HARDWARE DATA, recorded with the room lights on and evaluated offline.
All models are trained in simulation only, without any fine-tuning on recordings, and are the models of the main paper, seed 0, unless stated otherwise.

\subsection{Recordings}
\label{sec-real-recordings}
The event camera is strapped to the forehead of the robot and looks forward and down (pitch of about 25 degrees in the standing recording, estimated per session from the inertial sensor of the camera).
The robot state is recorded at the same time by a laptop on the network of the robot, with the source time stamps of the robot computer.
In the turning and walking recordings the two clocks are aligned by the correlation of the gyroscope of the camera with the rotation computed from the robot state, which gives offsets of 9.5 and 11.9\,ms.
The standing recording has no motion to correlate and uses the source time stamps without a correction.
Tab.~\ref{tab:real}, Figs.~\ref{fig:teaser} and~\ref{fig:real_robot} and the football and person forecasts of the main paper use three recordings of one day, one with the robot standing, one with the robot turning in place and one with the robot walking, of nine minutes or more each.
In every recording a football is rolled or thrown through the view and a person fetches it, and each recording has a part with no moving object in view.
The intrinsics, the position and the yaw of the camera were not calibrated and are set to the values of the simulated camera.
Pitch and roll were estimated per recording (25.3 and 1.1 degrees standing, 25.5 and 1.1 turning, 26.3 and 1.4 walking).
An error of the assumed intrinsics enters the compensation of the camera rotation in all results of this section, and its size is not known.
All persons who appear in the recordings of the physical robot are authors of this paper, who consented to being recorded and to the use of the recordings in this work.
In the tennis-ball recordings, pictures marked as showing a person or a hand were not scored, and no result on persons is reported from them.
No institutional review was sought, because the authors do not regard these recordings, which show only authors of this paper and serve to test the perception of the robot, as research on human subjects.

\subsection{Labels}
Label pictures were drawn in groups of three, at $t$, $t+50$\,ms and $t+100$\,ms, with one group per second in the parts of each recording in which the football is rolled or thrown.
An AI assistant proposed an outline for every moving object from the event pictures alone, without any model output.
Of the 3,831 label pictures, it proposed outlines in 1,349, proposed 1,801 as empty and marked 681 as unsure.
An author then checked every picture with a proposed outline in a labelling tool, corrected, added or removed outlines and left out 56 of these pictures.
The 681 pictures marked as unsure were left out without a check by hand.
The final set has 1,293 pictures with objects (402 football and 991 person instances) and 1,801 pictures that were proposed as empty and were not checked by hand.
The rules were fixed before scoring.
A ball is a circle at the end of its streak, a ball that has stopped is not labelled, and a ball that is held or carried belongs to the outline of the person.
A person is one coarse outer outline that includes the gap between the legs and excludes the shadow on the floor.
Pictures that show only a shadow, a person who is nearly still, or heavy smear during a fast turn are left out, and so is a ball whose centre lies outside the picture.
Because a person moves during the window, the outlines of persons include the smear over the 50\,ms of the picture.

\begin{table*}[!tp]
\centering
\small
\fit{%
\begin{tabular}{@{}lcccc@{}}
\toprule
Method & Forecast $+50$\,ms & Copy $+50$\,ms & Forecast $+100$\,ms & Copy $+100$\,ms \\
\midrule
MAS-style & 47.7 / 55.0 & 47.7 / 54.7 & 31.8 / 27.6 & 31.8 / 28.1 \\
Twin & 48.4 / 63.4 & 39.9 / 37.1 & 33.6 / 33.6 & 22.7 / 16.7 \\
PRED (zeroed) & 50.7 / 62.9 & 40.1 / 37.8 & 35.4 / 34.8 & 22.5 / 17.2 \\
PRED & 42.2 / 45.5 & 38.4 / 35.8 & 20.0 / 10.4 & 21.4 / 16.4 \\
PRED, const.\ vel. & 48.8 / 59.2 & 38.4 / 35.8 & 34.0 / 32.8 & 21.4 / 16.4 \\
\bottomrule
\end{tabular}}
\caption{\textbf{REAL HARDWARE DATA.} Football forecasts on the three football recordings (402 instances), IoU / R@0.5 in percent against the label at the forecast time. Copy is the current mask of the same model scored against the future label. PRED, const.\ vel.\ replaces the learned camera-motion predictor by a constant-velocity extrapolation of the measured camera motion and was introduced after the predictor failed on the robot.}
\label{tab-real-fc-ball}
\end{table*}
\subsection{False marks without a moving object}
Tab.~\ref{tab:real} of the main paper gives the share of pixels labelled IMO in the parts with no moving object in view.
An AI assistant viewed these parts on contact sheets with one picture every 0.5\,s and found no person and no ball in them, and the standing part was viewed in this way only after the paper deadline.
While the robot stands, PRED marks 0.001\% of the pixels and the other three models mark nothing.
While it turns and walks, PRED marks 0.16\% and 0.66\% of the pixels, 16.9 and 6.4 times fewer than Twin, and with the robot inputs set to zero the false marks return to the level of the events-only models.

\subsection{Segmentation of the labelled objects}
\label{sec-real-seg}
We first clarify which pictures the columns for all objects in Tab.~\ref{tab:real} of the main paper use, whose caption names the 1,293 labelled windows.
Their precision and IoU count the 1,293 pictures with objects and, in addition, 1,801 label pictures that were proposed as empty and not checked by hand, 3,094 pictures in total, and every pixel marked in the empty pictures counts as false. Recall and the scores per object use the 1,293 pictures alone.
On the 1,293 pictures with objects alone, precision and IoU are 89.8 and 45.2 for PRED and 75.6 and 44.0 for Twin, against 83.4 and 43.5 and 55.7 and 36.5 with the empty pictures (seed 0). The lead of PRED in precision remains, and its lead in IoU is smaller. Tab.~\ref{tab-real-seeds} gives both versions for three training seeds (Sec.~\ref{sec-real-more}).
The football is segmented equally well by PRED and Twin.
The person is segmented worse by PRED when the robot walks (28.3 against 39.1 IoU), with a lower pixel recall in that recording (41.7 against 49.8), which is the weak point named in the main paper (Sec.~\ref{sec:real}).

\subsection{Forecasts}
\label{sec-real-fc}
Tab.~\ref{tab-real-fc-ball} is the forecast table that the main paper refers to (Sec.~\ref{sec:real}).
With the learned camera-motion predictor, PRED is below a copy of its own current mask at $+100$\,ms on the football.
The predictor is the original one of the main paper and not the noise-trained one, with which no forecast mask was computed on the recordings.
With a constant-velocity extrapolation of the measured camera motion in place of the original predictor, the football forecast is above the copy (34.0 against 21.4 IoU at $+100$\,ms, a difference of 12.6 points, $[10.5,14.6]$) and matches that of Twin in IoU (34.0 against 33.6 at $+100$\,ms and 48.8 against 48.4 at $+50$\,ms), while its R@0.5 at $+50$\,ms is lower (59.2 against 63.4), and for the person no method improves on its copy by more than 2 IoU points.
This variant was introduced after the predictor had failed on the robot, so it is not a result that was planned in advance.

\begin{figure*}[!tp]
\centering
\includegraphics[width=\linewidth]{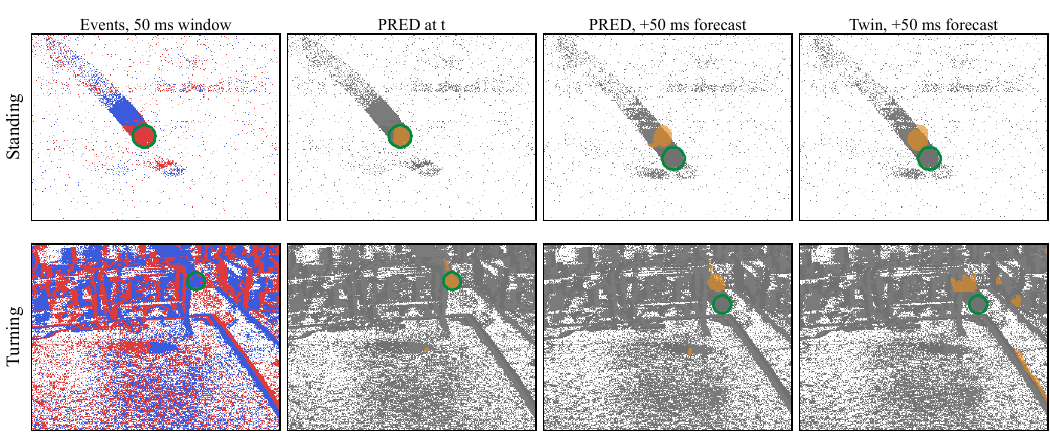}
\caption{\textbf{REAL HARDWARE DATA.} Failure cases of the football forecast at $+50$\,ms, chosen among the fastest football pairs and therefore not typical. The ball moves about 35 pixels in 50\,ms. Green outlines the label at the time of the mask, orange is the mask, drawn over the grey events of the 50\,ms window that ends at that time, and PRED uses the constant-velocity camera motion of the const.\ vel.\ rows. The first column shows the events of the 50\,ms input window, with the two polarities in red and blue.}
\label{fig-failure}
\end{figure*}

Fig.~\ref{fig-failure} shows two of the fastest footballs, and the last row of Fig.~\ref{fig:real_robot} of the main paper shows a close person of whom PRED misses a part.

\begin{table*}[!tp]
\centering
\small
\fit{%
\begin{tabular}{@{}lcccccc@{}}
\toprule
 & False marks $\downarrow$ & All objects & All objects, 1,293 & Football & Person & Person, walking \\
Model & turn / walk & Prec.\ / IoU & Prec.\ / IoU & IoU / R@0.5 & IoU / R@0.5 & IoU / R@0.5 \\
\midrule
Twin, seed 0 & 2.72 / 4.21 & 55.7 / 36.5 & 75.6 / 44.0 & 63.0 / 82.1 & 43.5 / 42.4 & 39.1 / 34.8 \\
Twin, seed 1 & 2.36 / 3.76 & 57.0 / 33.8 & 77.2 / 40.0 & 64.2 / 83.1 & 37.8 / 31.0 & 35.7 / 30.4 \\
Twin, seed 2 & 6.80 / 8.67 & 38.9 / 28.8 & 63.4 / 40.3 & 64.1 / 83.6 & 42.4 / 39.5 & 41.5 / 41.1 \\
Twin, mean & 3.96 / 5.55 & 50.5 / 33.0 & 72.1 / 41.4 & 63.8 / 82.9 & 41.2 / 37.6 & 38.7 / 35.4 \\
\midrule
PRED, seed 0 & 0.16 / 0.66 & 83.4 / 43.5 & 89.8 / 45.2 & 62.9 / 81.3 & 39.4 / 40.0 & 28.3 / 24.5 \\
PRED, seed 1 & 0.32 / 0.93 & 81.4 / 44.2 & 89.4 / 46.4 & 62.4 / 82.6 & 40.6 / 43.2 & 29.3 / 26.1 \\
PRED, seed 2 & 0.25 / 1.07 & 80.3 / 46.3 & 88.2 / 48.8 & 62.6 / 84.1 & 42.6 / 47.5 & 32.4 / 33.2 \\
PRED, mean & 0.24 / 0.89 & 81.7 / 44.6 & 89.2 / 46.8 & 62.6 / 82.7 & 40.9 / 43.6 & 30.0 / 27.9 \\
\bottomrule
\end{tabular}}
\caption{\textbf{REAL HARDWARE DATA}, analysis of Sec.~\ref{sec-real-more}. Current-time columns of Tab.~\ref{tab:real} of the main paper for the three training seeds of PRED and Twin on the football recordings, with the definitions of that table, and the person while the robot walks. The second column for all objects uses the 1,293 pictures with objects alone, without the label pictures proposed as empty. Seed 0 is the model of the main paper. MAS-style and PRED (zeroed) were evaluated for seed 0 only.}
\label{tab-real-seeds}
\end{table*}

\subsection{Why the camera-motion predictor fails on the robot}
We compare the forecast camera rotation with the rotation that the gyroscope of the camera measured afterwards, on two sessions of an earlier recording day.
The learned predictor is wrong by 1.3 to 1.4 degrees at $+50$\,ms and by 3.0 to 3.5 degrees at $+100$\,ms, several times the error of a constant-velocity extrapolation, and it reports a rotation of this size even while the robot stands still.
The cause is the range of its inputs.
On the robot the built-in controller stands and walks with straighter legs and other arm angles than the walking policy of the simulation, so several joint angles lie outside the range that the predictor saw in training, and injecting such joint angles into still windows of the simulation reproduces the constant false rotation.
In still windows of the simulation (SIMULATION), the false rotation is 0.14 degrees at $+50$ and at $+100$\,ms (518 windows, selected from sequences of all splits, training sequences included). With the joint angles of a standing recording of the robot it is 1.10 and 2.65 degrees (226 windows), against 1.12 and 2.70 degrees in the part of that recording from which the joint angles are taken (902 windows).

\subsection{Tennis ball}
On two sessions of another recording day a tennis ball was thrown or rolled while the robot turned in place.
At the current time PRED finds 48\% and 39\% of the balls, against 31\% and 14\% for Twin, and its precision is eleven to twelve times higher.
No forecast works for this object, with a recall of at most 5\% at $+50$\,ms and at most 1\% at $+100$\,ms for every method, which is the level of a copy of the current mask.

\subsection{Further analysis and limitations}
\label{sec-real-more}
The analysis of this subsection adds detail to Sec.~\ref{sec:real} of the main paper.
It was computed after the paper deadline. All models that it uses were trained before the deadline, no checkpoint was selected and no hyperparameter was tuned for them, and no number of the paper changes.
\paragraph{Training seeds on the physical robot.}
The simulation tables of the main paper pool three training seeds (Sec.~\ref{sec:setup-exp}), whereas Tab.~\ref{tab:real} of the main paper and the other tables of this section use seed 0 of every model.
Seed 0 was the only seed that was run on the recordings before the paper deadline, and the other two seeds were first run on them afterwards, so the seed of the main paper was not selected on these recordings.
Tab.~\ref{tab-real-seeds} repeats the current-time columns of Tab.~\ref{tab:real} of the main paper for the three training seeds of PRED and Twin, and the values of seed 0 reproduce the submitted ones.
Averaged over the seeds, PRED marks 0.24\% and 0.89\% of the pixels falsely while the robot turns and walks, against 3.96\% and 5.55\% for Twin.
The football is segmented equally well ($-1.2$ IoU points, $[-3.4,+0.8]$).
For persons, the difference between PRED and Twin over all recordings is $-0.4$ IoU points ($[-2.5,+1.6]$, and $-4.1$, $+2.7$ and $+0.2$ for the three seeds), so the deficit of 4.1 points of seed 0 does not hold across the seeds.
While the robot walks, PRED stays below Twin in every seed ($-8.7$ points, $[-14.1,-3.9]$, and $-10.8$, $-6.4$ and $-9.0$ for the three seeds), and while it stands it is, averaged over the seeds, $5.6$ points above ($[+3.9,+7.4]$, and $-0.3$, $+8.1$ and $+9.1$ for the three seeds).
The differences are paired over the labelled objects, with 95\% bootstrap intervals over blocks of 2\,s.

\end{document}